\pdfoutput=1
\documentclass[letterpaper]{article}
\usepackage[preprint]{aaai2027}
\usepackage[hyphens]{url}
\usepackage{graphicx}
\usepackage{natbib}
\usepackage{caption}
\usepackage{booktabs}
\usepackage{amsmath}
\usepackage{amssymb}
\usepackage{algorithmic}
\usepackage{multirow}
\newcommand{\ones}{\mathbf{1}}
\newcounter{algorithm}

\title{OctGrow: Efficient 3D Generation via Sparse Octree Growth}
\author{
    Liewen Liao\textsuperscript{\rm 1}\equalcontrib,
    Han Li\textsuperscript{\rm 1}\equalcontrib,
    Yaoming Wang\textsuperscript{\rm 2}\thanks{Project Leader.},
    Zijun Zhao\textsuperscript{\rm 1},\\
    Chunyu Feng\textsuperscript{\rm 1},
    Songan Zhang\textsuperscript{\rm 1}\corresponding,
    Ming Yang\textsuperscript{\rm 1}
}
\affiliations{
    \textsuperscript{\rm 1}Shanghai Jiao Tong University\\
    \textsuperscript{\rm 2}East China Normal University\\
    \{liaolw, qingshi9974, zijun\_zkir, fengchunyu, songanz, mingyang\}@sjtu.edu.cn,
    wang\_yaoming@ecnu.edu.cn\\[3pt]
    \textit{Extended version of the paper accepted at AAAI-27.}
}

\begin{document}

\maketitle
\pagestyle{plain}

\begin{abstract}
High-resolution 3D generation remains costly because volumetric computation scales cubically with resolution. Existing multiscale 3D methods apply coarse-to-fine computation mainly to geometry, leaving node-latent synthesis until after the final computational domain is constructed. Consequently, the entire node-latent trajectory is computed on the finest domain, while geometry and node-latent generation remain sequential. We introduce OctGrow, a conditional 3D generation paradigm that aligns multiscale geometry refinement and node-latent transport throughout sparse-octree growth, moving early latent computation to coarse domains and allowing the two processes to overlap through pipeline-parallel inference. OctGrow realizes this coupling through two components. To recursively construct the computational domains as parent-conditioned refinements, we propose Conservative Surface Density, a geometry representation that explicitly parameterizes scale-local surface geometry and cross-scale allocation. To transport node latents across the changing computational domains while maintaining cross-scale probability-path continuity, we formulate Sparse Octree Flow with sparsity-aware re-noising for variable-cardinality child groups. Evaluated under text conditioning on Toys4K, OctGrow maintains competitive rendering quality while reducing generator FLOPs by 80.2\% and achieving a $2.27\times$ amortized end-to-end speedup at batch size 4.
\end{abstract}

\section{Introduction}

High-fidelity 3D generation remains computationally demanding because volumetric cost grows cubically with spatial resolution. Representation-centric methods mitigate this scaling by reducing spatial dimensionality with triplanes and related feature fields~\cite{EG3D,RODIN,LN3Diff,SAR3D}, or by restricting generation to finite collections of points and primitives~\cite{PointE,Shape2VecSet,TopiaXL,GaussianCube}. Sparse-voxel methods exploit spatial sparsity through geometry-first cascades: geometry first defines a surface-active computational domain, followed by visual node-latent generation at its active voxels~\cite{TRELLIS,TRELLIS2,Amodal3R,SAM3D}. Although this organization confines high-dimensional feature synthesis to geometrically relevant locations, existing cascades typically operate at a single target resolution. The final computational domain is constructed before node-latent generation, and the complete node-latent trajectory is computed on that domain. Visual-synthesis cost remains tied to the target-resolution active set, limiting further savings in a single-resolution formulation.

\begin{figure}[t]
\centering
\includegraphics[width=\columnwidth]{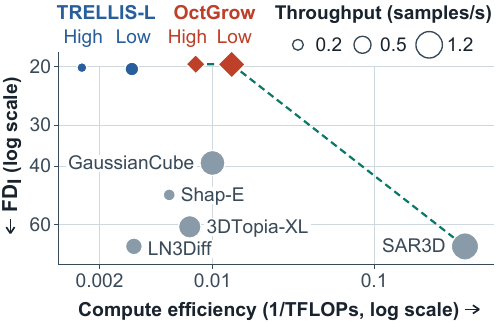}
\caption{Quality--efficiency Pareto frontier on Toys4K. Marker area indicates throughput. At batch size 4 on one GPU, OctGrow$_{\mathrm{High}}$ uses 80.2\% fewer generator FLOPs and achieves a $2.27\times$ end-to-end speedup over TRELLIS-L$_{\mathrm{High}}$.}
\label{fig:quality-efficiency-pareto}
\end{figure}

Multiscale generation provides a complementary mechanism: early generative stages operate at coarse resolutions, while high-resolution computation is introduced only for fine-scale structure. Prior coarse-to-fine octree generators progressively refine octree structure and geometry across resolution levels~\cite{OGN,OctFusion}. Their intermediate octree levels construct the computational-domain hierarchy but do not carry an evolving node-latent trajectory. Consequently, any subsequent node-latent synthesis operates on the resolved finest domain, preserving a sequential geometry-to-latent dependency. We introduce \emph{OctGrow}, a paradigm that formulates complete 3D asset generation as a scale-aligned progression over sparse-octree growth: geometry progressively resolves the computational domains, while a cross-scale flow transports node latents along the same evolving hierarchy. At each level, the resolved geometry state determines the current computational domain for node-latent transport and conditions its refinement to the next scale. Under this scale-aligned progression, early flow integration on coarse domains reduces node-latent computation, and unidirectional scale-wise dependencies enable concurrent next-scale geometry refinement and current-scale node-latent transport.

OctGrow introduces \emph{Conservative Surface Density} (CSD), a joint representation of current-scale geometry and cross-scale allocation, thereby reducing full multiscale geometry generation to recursive parent-conditioned local refinement. The coarsening-closed density makes child-to-parent aggregation exact, and the normalized child-allocation distribution provides a structured prior for parent-to-child refinement; together, the two components reduce ambiguity in both cross-scale directions. Voxel-center signed distances lack an exact aggregation rule, occupancy alone leaves the child configuration underdetermined, and learned hierarchical features in XCube and SCube~\cite{ren2024xcube,ren2024scube} condition next-scale generation but leave the cross-scale transition implicit. During generation, CSD-derived child densities serve as a soft prior rather than an equality constraint, preserving cross-scale guidance while allowing the finer-scale model to resolve condition-specific details not determined at the coarser scale. A shared scale-conditioned model recursively applies the same parent-conditioned refinement across levels to construct the multiscale computational domains.

OctGrow formulates node-latent generation as \emph{Sparse Octree Flow} (SOF), transporting node latents along a single multiscale probability path over the evolving sparse-octree domains, with the target node-latent distribution as the terminal marginal. This formulation builds on PyramidFlow~\cite{PyramidFlow}, where adjacent stages of a dense resolution pyramid are connected through upsampling and re-noising to maintain probability-path continuity. OctGrow's node-latent generation is defined over a sparse octree, where each parent may retain a different number of children during a cross-scale transition. To maintain cross-scale noise-distribution consistency as the computational domain changes, we derive \emph{sparsity-aware re-noising}: it defines a reference transition on the full child group and obtains each sparse transition as its retained marginal. This construction extends PyramidFlow's distribution matching across scale transitions to varying retained-child cardinalities, preserving probability-path continuity throughout sparse-octree growth.

Together, CSD-based geometry refinement and Sparse Octree Flow define the OctGrow generator, whose scale-wise organization further admits pipeline-parallel inference. As shown in Figure~\ref{fig:quality-efficiency-pareto}, OctGrow achieves competitive rendering quality relative to TRELLIS-L (100 steps) while reducing generator FLOPs by 80.2\% and achieving a $2.27\times$ amortized end-to-end speedup at batch size 4.

Our contributions are threefold:
\begin{itemize}
\item We introduce \emph{OctGrow}, a generative formulation for complete 3D asset generation over sparse-octree growth, in which geometry-driven computational domains and node latents progress jointly via scale-aligned domain conditioning across octree levels, admitting pipeline-parallel inference.

\item We formulate \emph{Sparse Octree Flow} as a single multiscale probability path across the computational domains generated during sparse-octree growth. We derive sparsity-aware re-noising that preserves probability-path continuity while accommodating a variable number of active children per parent.

\item We propose \emph{Conservative Surface Density} (CSD), a cross-scale geometry representation with exact child-to-parent aggregation under octree coarsening and explicit parent-to-child allocation, reducing multiscale geometry generation to recursive parent-conditioned local refinements.
\end{itemize}

\section{Related Work}

\subsection{3D Generation}

Representation-centric 3D generators reduce volumetric cost by encoding assets in compact latent forms, including triplanes and neural fields~\cite{LN3Diff,SAR3D}, finite vector or primitive sets~\cite{Shape2VecSet,TopiaXL}, and structured Gaussian grids~\cite{GaussianCube}. These designs reduce spatial dimensionality or token count without coupling generation to the progressive construction of a sparse computational domain.

At the pipeline level, \emph{geometry-first cascades} first generate geometry, which restricts subsequent feature or texture computation to geometry-relevant regions. Mesh- and field-based systems such as Hunyuan3D 2.5 and Step1X-3D generate shape or TSDF before texture or material synthesis, while LATTICE further factors shape generation into a sparse voxelized anchor followed by detailed geometry generation~\cite{Hunyuan3D25,Step1X3D,LATTICE}. TRELLIS first generates a surface-active sparse structure and then synthesizes Structured Latent (SLAT) features at its active voxels~\cite{TRELLIS}. TRELLIS.2 first determines geometry through a sparse occupancy layout and then generates surface-detail and material latents within the active voxels~\cite{TRELLIS2}. Direct3D-S2 scales sparse-volume diffusion to high resolutions through spatial sparse attention over active voxels~\cite{Direct3DS2}, reducing single-scale attention cost at the target resolution rather than moving early latent computation onto coarser octree domains. TexOct constructs an octree from given geometry and defines texture diffusion on its fixed computational domain~\cite{TexOct}.

Hierarchical 3D systems organize coarse-to-fine construction through recursive topology prediction~\cite{OGN}, wavelet-tree subband pruning~\cite{MakeAShape}, sparse-voxel diffusion~\cite{ren2024xcube,ren2024scube}, image-conditioned adaptive subdivision~\cite{MS3D}, shared multiscale diffusion~\cite{OctFusion}, or autoregressive octree factorization~\cite{OctreeTransformer,OctGPT}. Recent adaptive octree representations further improve geometric compactness: GALA places geometry-aware local adaptive grids within surface-localized octree leaves for cascaded shape diffusion~\cite{GALA}, while OAT uses octree-based adaptive tokenization to allocate compact variable-length token sequences for autoregressive shape generation~\cite{OAT}. Overall, these hierarchical methods factorize geometry or compress shape tokens without transporting visual node latents along a growing sparse domain. In contrast, OctGrow formulates complete 3D asset generation as a scale-aligned progression over sparse-octree growth, pairing CSD's explicit density and child-allocation transitions with Sparse Octree Flow's cardinality-aware latent transport across the evolving domains.

\begin{figure*}[t]
\centering
\includegraphics[width=0.94\textwidth]{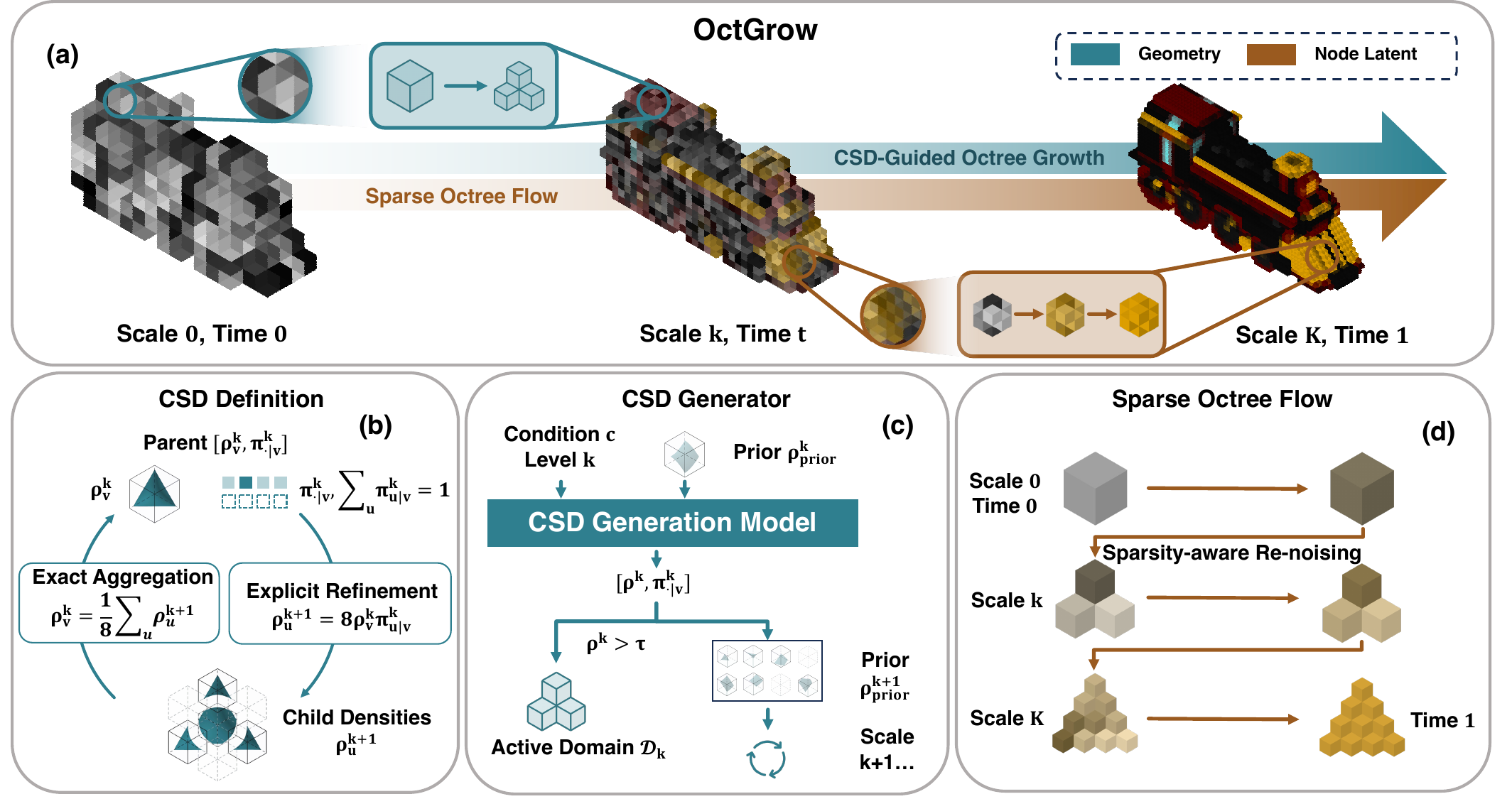}
\caption{Overview of OctGrow. Teal denotes CSD geometry variables, and amber denotes node latents. (a) OctGrow treats octree levels as progressively revealed computational domains. (b) CSD represents surface geometry through surface density $\rho$ and a child allocation distribution $\pi_{\cdot|v}$, providing exact child-to-parent aggregation and explicit parent-to-child refinement. (c) At scale $k$, the CSD decoder predicts CSD values for candidate children of the previous domain; thresholding decoded density defines $\mathcal{D}_k$, while allocation-derived density remains a soft prior for the next scale. (d) Sparse Octree Flow transports node latents across generated sparse domains using sparsity-aware re-noising for retained child groups.}
\label{fig:main}
\end{figure*}

\subsection{Multiscale Generative Modeling}

Multiscale generation can be formulated autoregressively by treating resolution levels as generation units. VAR replaces next-token prediction with coarse-to-fine next-scale prediction over multiscale discrete token maps, with subsequent work extending its tokenization or scale-wise decoding~\cite{VAR,Infinity,HART,HMAR}. Under this paradigm, SAR3D autoregressively generates multiscale latent triplanes~\cite{SAR3D}.

Multiscale diffusion and flow models distribute generative computation across a sequence or collection of scale-dependent computational domains. Cascaded diffusion uses separately optimized stages at increasing scales~\cite{CascadedDiffusion}. DFM applies flow matching independently at different decomposition levels, while LapFlow jointly processes the active scales of a predefined Laplacian pyramid using coarse-to-fine causal attention, avoiding explicit inter-scale bridges~\cite{DFM,LapFlow}. A transition-based line explicitly transports generative states between successive domains: f-DM links multi-stage diffusion through progressive signal transformations such as downsampling~\cite{fDM}, Relay Diffusion transfers low-resolution states into statistically compatible high-resolution diffusion states through blurring and block noise~\cite{RelayDiffusion}, and PyramidFlow connects regular-grid stages within a unified flow trajectory through upsampling and re-noising that maintains probability-path continuity~\cite{PyramidFlow}. Building on this line, Sparse Octree Flow transports node latents along a single probability path over the changing computational domains revealed during sparse-octree growth, using sparsity-aware re-noising to maintain cross-scale noise-distribution consistency as retained-child cardinality varies.

\section{Methodology}

OctGrow formulates conditional 3D asset generation as scale-aligned geometry refinement and node-latent transport over a growing sparse octree (Figure~\ref{fig:main}). Across levels, Conservative Surface Density (CSD) constructs the sparse computational domains, while Sparse Octree Flow (SOF) transports Structured Latent (SLAT) node features that encode local shape and appearance for the shared decoder. This one-way, scale-local dependency shifts early latent computation to coarse domains and admits pipeline-parallel inference.

We first define the evolving domains and generative states (Section~\ref{sec:method-setup}), then introduce CSD and recursive octree generation (Sections~\ref{sec:method-csd}--\ref{sec:method-octree}), Sparse Octree Flow (Section~\ref{sec:method-feature}), and pipeline-parallel inference (Section~\ref{sec:method-inference}).

\subsection{Generative Formulation over Sparse-Octree Growth}\label{sec:method-setup}

Given an external condition $c$, OctGrow defines complete 3D generation as the evolution of a generative state across octree levels $k=0,\ldots,K$. The state at level $k$ comprises a sparse computational domain $\mathcal{D}_k$, a geometry field $\mathbf{G}_k$, and a node-latent field $\mathbf{F}_k$. The domain sequence $\mathcal{D}_0,\ldots,\mathcal{D}_K$ forms the generated sparse octree hierarchy. Because all levels share the same condition $c$, we omit it from the notation below.

The three state components have distinct functions. The computational domain $\mathcal{D}_k$ identifies the active cells at level $k$, while $\mathcal{C}(\mathcal{D}_k)$ comprises its candidate children at the next level. The geometry field $\mathbf{G}_k$ represents the current-scale geometry together with the information that conditions its refinement toward these children; CSD instantiates this field. The node-latent field $\mathbf{F}_k$ encodes the local shape and appearance attributes required for final 3D generation. For the within-scale flow at level $k$, $\mathbf{F}_k^{\mathrm{in}}$ and $\mathbf{F}_k^{\mathrm{out}}$ denote its input and output fields, respectively.

A scale advance consists of two aligned transitions. The geometry transition generates $(\mathcal{D}_{k+1},\mathbf{G}_{k+1})$ from $(\mathcal{D}_k,\mathbf{G}_k)$ over the candidate domain $\mathcal{C}(\mathcal{D}_k)$. On the current domain, the latent flow evolves $\mathbf{F}_k^{\mathrm{in}}$ to the stage endpoint $\mathbf{F}_k^{\mathrm{out}}$. Once $\mathcal{D}_{k+1}$ has been generated, the cross-scale latent transition maps $\mathbf{F}_k^{\mathrm{out}}$ to the next-stage initial state $\mathbf{F}_{k+1}^{\mathrm{in}}$ on $\mathcal{D}_{k+1}$. Crucially, cross-branch conditioning is unidirectional: geometry supplies the active domains $\{\mathcal{D}_k\}$ to the latent flow with no latent-to-geometry feedback, enabling pipeline-parallel overlap across levels. Repeating these transitions from coarse to fine yields the final domain $\mathcal{D}_K$ and node-latent field $\mathbf{F}_K$.

\subsection{Conservative Surface Density}\label{sec:method-csd}

For geometry refinement, we instantiate $\mathbf{G}_k$ with CSD, which parameterizes both the geometry resolved at the current level and its refinement to the next level. Recursive octree generation repeatedly resolves a parent geometry state over its spatial children. Although conventional geometry signals can be applied at each level, their parent values do not necessarily specify how geometry should be distributed after subdivision, leaving the cross-scale transition implicit. CSD reduces this ambiguity by coupling a scale-specific geometry field with an explicit child allocation.

For a target surface $\mathcal{S}$, let $v$ be an octree node and $\mathcal{C}(v)$ its eight spatial children. CSD defines the geometry value at $v$ as the surface density $\rho_v=\operatorname{Area}(\mathcal{S}\cap v)/\operatorname{Vol}(v)$. Because the children partition $v$, their intersection areas are additive, and each child occupies one eighth of the parent volume. The density therefore satisfies
\begin{equation}
\rho_v
=
\frac{1}{8}
\sum_{u\in\mathcal{C}(v)}
\rho_u.
\label{eq:csd-aggregation}
\end{equation}
The CSD construction thus enforces representation-level conservation: for adjacent-scale fields derived from the same geometry, volume-weighted aggregation of the child densities exactly recovers the parent density.

Child-to-parent conservation alone does not determine the inverse refinement, since multiple child configurations can have the same aggregate. For a parent with $\rho_v>0$, CSD additionally defines the normalized child allocation
\begin{equation}
\begin{aligned}
\pi_{u|v} &= \frac{\operatorname{Area}(\mathcal{S}\cap u)}{\operatorname{Area}(\mathcal{S}\cap v)},
& \sum_{u\in\mathcal{C}(v)}\pi_{u|v} &= 1,\\
\rho_u &= 8\rho_v\pi_{u|v},
& u &\in\mathcal{C}(v).
\end{aligned}
\label{eq:csd-refinement}
\end{equation}
Given $\rho_v$ and $\pi_{\cdot|v}$, the refinement relation determines the child densities while preserving Equation~\eqref{eq:csd-aggregation}. Accordingly, for $k<K$, $\mathbf{G}_k$ contains $\rho_v$ at every $v\in\mathcal{D}_k$ and $\pi_{\cdot|v}$ wherever $\rho_v>0$; at the finest level, $\mathbf{G}_K$ retains only $\rho_v$ because no outgoing refinement is required.

The two components have distinct roles. The density field represents current-level geometry and is closed under coarsening, whereas the allocation field explicitly parameterizes its parent-to-child refinement. Together, they encode the current geometry and its adjacent-scale transition, reducing next-scale prediction to parent-conditioned local refinement.

\subsection{CSD-Guided Multiscale Octree Generation}\label{sec:method-octree}

OctGrow constructs the octree hierarchy by recursively generating CSD fields from coarse to fine with a single scale-conditioned generator. At every subsequent level, the predicted density instantiates the current sparse computational domain; at every level before the finest, the density and child allocation define a refinement prior for the next level. This recurrence therefore formulates each scale as the same parent-conditioned local refinement problem.

\paragraph{Scale-conditioned CSD generation.}
The coarsest stage operates on a full coarse grid $\mathcal{D}_0$ with all cells active and a null parent prior. For $k>0$, generation operates on $\mathcal{C}(\mathcal{D}_{k-1})$, which is determined entirely by the previously generated domain. A CSD VAE defines a compact latent space. Conditioned on the external condition, the level index, and the parent-derived density prior, a conditional flow-matching model trained with the standard velocity-matching objective generates a CSD latent, which the VAE decoder maps to a nonnegative density $\rho_v$ (via softplus) and a normalized child allocation $\pi_{\cdot|v}$ (via softmax). The finest-level allocation is discarded; hereafter, $\rho$ and $\pi$ denote the predicted quantities.

For $k>0$, small residual predictions in geometrically inactive candidate cells are filtered when instantiating the sparse computational domain:
\begin{equation}
\mathcal{D}_k
=
\left\{
v\in\mathcal{C}(\mathcal{D}_{k-1})
\;:\;
\rho_v>\tau
\right\},
\qquad k>0,
\label{eq:active-domain}
\end{equation}
where $\tau$ is a small inference threshold reported in the experimental setup. Because $\mathcal{C}(\mathcal{D}_{k-1})$ is known before CSD generation and $\rho$ only selects retained cells, this formulation avoids a circular dependency. Thresholding only instantiates the discrete domain; $\rho$ remains a continuous geometry field.

\paragraph{Parent-derived refinement prior.}
For every $v\in\mathcal{D}_k$ with $k<K$, the predicted CSD state defines a density prior on its candidate children:
\begin{equation}
\rho_u^{\mathrm{prior}}
=
8\rho_v\pi_{u|v},
\qquad
u\in\mathcal{C}(v).
\label{eq:csd-prior}
\end{equation}
Applying Equation~\eqref{eq:csd-prior} to all nodes in $\mathcal{D}_k$ yields a prior field on $\mathcal{C}(\mathcal{D}_k)$ that, by normalization of $\pi$, aggregates exactly to the predicted parent density. Although the CSD representation is defined to satisfy exact cross-scale conservation, we relax this relation during generation to accommodate generation errors: the child density derived from the predicted parent CSD serves as a soft prior, rather than an equality constraint, for the next-scale prediction. The density predicted at the next scale may deviate from this soft prior to correct upstream generation and decoding errors rather than propagating them under a hard conservation constraint; it determines $\mathcal{D}_{k+1}$ through Equation~\eqref{eq:active-domain}.

Starting from $\mathcal{D}_0$, recursive application of the shared generator produces $\{(\mathcal{D}_k,\mathbf{G}_k)\}_{k=0}^{K}$. The resulting hierarchy provides the evolving domains for Sparse Octree Flow.

\subsection{Sparse Octree Flow for Node Latents}\label{sec:method-feature}

PyramidFlow~\cite{PyramidFlow} constructs a single multiscale probability path as a sequence of scale-specific straight flow-matching stages. It starts from an i.i.d. Gaussian field, written as $\mathbf{F}_0^{\mathrm{in}}=\epsilon_0$ on $\mathcal{D}_0$ in our notation, and connects adjacent boundary distributions through upsampling and Gaussian re-noising until reaching the target distribution at the final scale. \emph{Sparse Octree Flow} (SOF) adopts the same scheduling and boundary-matching construction, specialized to the fixed eight-child blocks of a sparse octree, over the domains progressively instantiated by CSD. To accommodate the varying child cardinality of each parent at cross-scale transitions, we define the re-noising distribution for every retained child set as the corresponding marginal of a fixed full-child Gaussian reference. This maintains probability-path continuity across all retained-child configurations. SOF consumes CSD only through the instantiated domains $\{\mathcal{D}_k\}$; CSD density and allocation values do not enter the node-latent flow.

\paragraph{Multiscale latent trajectory.}
At each octree level, a shared model parameterizes one standard straight flow-matching stage. The shared model is conditioned on the external condition $c$, the level index $k$, and the global flow time $t$, and is trained with the standard velocity-matching objective on the corresponding stage path. Let $\mathbf{F}_k^\star$ denote the clean node-latent target on $\mathcal{D}_k$; coarser targets are obtained by average pooling over each parent's retained children. Let $\mathcal{U}$ denote zero-order upsampling that copies each parent latent to its retained children at the next level, and let $t_k^{\mathrm{in}}$ and $t_k^{\mathrm{out}}$ denote the global flow times at the input and output boundaries of stage $k$; under the straight path, they are also the clean-signal coefficients. For $k>0$, the endpoints are coupled using the same i.i.d. Gaussian field $\epsilon_k$ on $\mathcal{D}_k$:
\begin{equation}
\begin{aligned}
\mathbf{F}_k^{\mathrm{in}}
&=t_k^{\mathrm{in}}\mathcal{U}(\mathbf{F}_{k-1}^\star)
+(1-t_k^{\mathrm{in}})\epsilon_k,\\
\mathbf{F}_k^{\mathrm{out}}
&=t_k^{\mathrm{out}}\mathbf{F}_k^\star
+(1-t_k^{\mathrm{out}})\epsilon_k.
\end{aligned}
\label{eq:stage-endpoints}
\end{equation}
The output expression also applies at $k=0$. We use the same uniform scheduling construction as PyramidFlow, specialized to the eight-child reference,
\[
\begin{gathered}
t_k^{\mathrm{out}}=\frac{k+1}{K+1},\qquad t_0^{\mathrm{in}}=0,\\
t_k^{\mathrm{in}}=\frac{k}{\sqrt{8}(K+1-k)+k},\qquad k>0,
\end{gathered}
\]
which gives $t_K^{\mathrm{out}}=1$ at the final stage. The $\sqrt{8}$ factor follows from the fixed eight-child Gaussian reference, whose retained marginals define the sparse transitions below.
For $k<K$, adjacent stages are connected through
\begin{equation}
\mathbf{F}_{k+1}^{\mathrm{in}}
=a_k\mathcal{U}(\mathbf{F}_k^{\mathrm{out}})+b_k\Xi_{k+1},
\label{eq:cross-scale-flow}
\end{equation}
where $\Xi_{k+1}$ is the Gaussian re-noising field defined below, drawn independently of the propagated state $\mathbf{F}_k^{\mathrm{out}}$ and clean targets. Moment matching for the eight-child reference gives $a_k=t_{k+1}^{\mathrm{in}}/t_k^{\mathrm{out}}$ and $b_k=\sqrt{7/8}\,(1-t_{k+1}^{\mathrm{in}})$. Under the Gaussian stage paths, these coefficients match the complete boundary distribution.

\paragraph{Full-child re-noising reference.}
Let $\xi_i$ denote the unscaled Gaussian re-noising variable assigned to candidate child $i\in\mathcal{C}(v)$. Following PyramidFlow's signal-preserving re-noising construction, we use a jointly Gaussian, permutation-symmetric (exchangeable), unit-variance reference whose complete group contains no mean component, $\sum_{i\in\mathcal{C}(v)}\xi_i=0$, leaving the shared component to the copied parent latent. By exchangeability and the zero-sum constraint, its covariance over the eight candidate children is
\begin{equation}
\operatorname{Cov}[\xi_i,\xi_j]
=
\begin{cases}
\mathbf{I}, & i=j,\\
-\gamma\mathbf{I}, & i\neq j,
\end{cases}
\qquad
\gamma
=
\frac{1}{|\mathcal{C}(v)|-1}
=
\frac{1}{7}.
\label{eq:full-group-covariance}
\end{equation}
where $\mathbf{I}$ is the identity over node-latent channels and $\gamma$ is the magnitude of the negative sibling correlation, fixed throughout octree growth. Together with $a_k$ and $b_k$, these negative cross-covariances cancel the sibling correlation introduced by parent-to-child copying and recover the stage-$(k+1)$ starting covariance. When geometry retains only a subset, its re-noising variables follow the corresponding marginal of the same full-group Gaussian. Thus, every retained child has unit marginal covariance in the unscaled re-noising distribution, and every retained sibling pair has covariance $-\mathbf{I}/7$, regardless of how many other children are retained.

\paragraph{Sparsity-aware re-noising.}
For a parent $v$ with $n_v\geq1$ retained children, indexed by $i=1,\ldots,n_v$, we draw mutually independent $e_i\sim\mathcal{N}(\mathbf{0},\mathbf{I})$ and define
\begin{equation}
\begin{aligned}
\bar e_v
&=
\frac{1}{n_v}\sum_{i=1}^{n_v}e_i,\\
\xi_i
&=
\sqrt{1+\gamma}\,(e_i-\bar e_v)
+
\sqrt{1-(n_v-1)\gamma}\,\bar e_v.
\end{aligned}
\label{eq:sparse-renoising}
\end{equation}

\begin{table*}[!t]
\centering
\small
\begin{tabular*}{\textwidth}{@{\extracolsep{\fill}}lcccccccc@{}}
\toprule
Method
& CLIP $\uparrow$
& FD$_I$ $\downarrow$
& KD$_I$ $\downarrow$
& FD$_D$ $\downarrow$
& KD$_D$ $\downarrow$
& FD$_P$ $\downarrow$
& E2E Lat. (s) $\downarrow$
& TFLOPs $\downarrow$ \\
\midrule
Shap-E & 22.92 & 48.71 & 1.47 & 549.18 & 66.02 & 28.53 & 4.01 & 185.34 \\
3DTopia-XL & 20.81 & 60.78 & 2.18 & 646.37 & 90.17 & 28.94 & 1.14 & 138.31 \\
LN3Diff & 18.17 & 69.61 & 3.08 & 745.73 & 119.93 & 32.43 & 2.05 & 306.70 \\
GaussianCube & 22.43 & 39.03 & 0.83 & 529.03 & 71.34 & 43.36 & 0.92 & 100.09 \\
OctGPT & 15.53 & 86.15 & 3.73 & 964.86 & 183.65 & 48.70 & 31.26 & 2515.90 \\
SAR3D & 20.78 & 69.65 & 3.29 & 729.03 & 129.21 & 27.25 & \textbf{0.78} & \textbf{2.74} \\
\midrule
TRELLIS-L$_{10+10}$ & 24.48 & 20.58 & 0.17 & 239.74 & 17.24 & 8.03 & 0.98 & 129.27 \\
\addlinespace[1pt]
TRELLIS-L$_{\mathrm{Low}}$ & 24.76 & 20.33 & 0.14 & 229.25 & 16.90 & \textbf{8.01} & 3.04 & 315.53 \\
OctGrow$_{\mathrm{Low}}$ & 24.52 & 19.69 & 0.12 & 202.80 & 12.54 & 13.31 & 1.23 (1.08) & 76.09 \\
\addlinespace[1pt]
TRELLIS-L$_{\mathrm{High}}$ & \textbf{24.92} & 20.14 & \textbf{0.09} & 223.36 & 14.78 & 8.21 & 5.59 & 643.19 \\
OctGrow$_{\mathrm{High}}$ & 24.53 & \textbf{19.66} & 0.11 & \textbf{202.68} & \textbf{11.95} & 12.57 & 2.46 (2.20) & 127.13 \\
\bottomrule
\end{tabular*}
\caption{Quality and efficiency on Toys4K. $I/D/P$ denote Inception-v3/DINOv2/PointNet++; CLIP and KD are $\times100$; method subscripts denote Low/High sampling configurations (and $10+10$ denotes a compute-matched reduced-step TRELLIS-L baseline). E2E Lat. spans the input condition through four $1024^2$ RGB orbit renders, averaged over 128 inputs at batch size 4. TFLOPs are per-sample generator computation. Timings use one H200; parenthesized OctGrow uses two, one per branch.}
\label{tab:main-quality}
\end{table*}

The $n_v$-dependent factorization directly samples the corresponding retained marginal of the same full-group reference without instantiating unretained children. Collecting these samples independently across parents forms $\Xi_{k+1}$ over $\mathcal{D}_{k+1}$; parents with no retained children contribute no variables to this domain. Appendix~\ref{sec:supp-renoising} gives the full derivation and covers the boundary cases.

Restricting the matched full-group boundary distributions to the retained children yields the corresponding marginal on both sides of each scale transition. Because Equation~\eqref{eq:sparse-renoising} samples this marginal exactly, the joint stage-boundary distribution over the complete retained domain remains matched for every retained-child configuration. Consequently, along every realized domain hierarchy, the joint node-latent probability path over all retained children remains continuous across all scale transitions. Recursive application links the coarse initial noise to the final node-latent field $\mathbf{F}_K=\mathbf{F}_K^{\mathrm{out}}$ on $\mathcal{D}_K$. Since latent transport at level $k$ is defined on $\mathcal{D}_k$, early flow stages operate on coarser domains, and only the terminal stage operates on the finest computational domain.

\subsection{Joint Growth and Pipeline-Parallel Inference}\label{sec:method-inference}

The scale-aligned formulation of geometry and node latents induces the level-wise dependency structure required for pipeline-parallel inference. In a conventional geometry-first cascade, the final computational domain $\mathcal{D}_K$ is a prerequisite for node-latent generation, enforcing a strictly sequential geometry-to-latent dependency. OctGrow instead defines a node-latent flow stage on every $\mathcal{D}_k$, together with a valid transition to $\mathcal{D}_{k+1}$, replacing this global dependency with scale-local dependencies throughout sparse-octree growth.

Inference starts by generating the coarsest CSD field $\mathbf{G}_0$ on the fixed domain $\mathcal{D}_0$ and initializing $\mathbf{F}_0^{\mathrm{in}}$ on the same domain. For $k<K$, once the current geometry state $(\mathcal{D}_k,\mathbf{G}_k)$ has been resolved, the geometry branch generates $(\mathcal{D}_{k+1},\mathbf{G}_{k+1})$. In parallel, the latent branch transports $\mathbf{F}_k^{\mathrm{in}}$ to $\mathbf{F}_k^{\mathrm{out}}$ on $\mathcal{D}_k$. The branches synchronize when $\mathcal{D}_{k+1}$ and $\mathbf{F}_k^{\mathrm{out}}$ are both available; Equation~\eqref{eq:cross-scale-flow} then transfers the latent field to $\mathcal{D}_{k+1}$ and initializes the next flow stage. Repeating this recurrence through $k=K-1$, followed by the terminal flow stage on $\mathcal{D}_K$, yields the final pair $(\mathcal{D}_K,\mathbf{F}_K)$. This pair is then decoded into renderable primitives, completing the OctGrow generation pipeline.

This organization yields two complementary gains: multiscale latent transport supplies the primary arithmetic savings by moving early flow stages to coarse domains, while the unidirectional scale-local dependencies admit bounded pipeline-parallel overlap between next-level geometry refinement and current-level latent flow (between a serial coarsest-CSD prefix and a serial finest-SOF tail).

\section{Experiments}\label{sec:experiments}

\subsection{Experimental Setup}\label{sec:exp-setup}

\paragraph{Training and inference.}
We train text-conditioned OctGrow on a 230K-object subset of ABO~\cite{collins2022abo}, HSSD~\cite{khanna2024habitat}, 3D-FUTURE~\cite{fu20213d}, and ObjaverseXL~\cite{deitke2023objaverse}. Its 1.2B-parameter CSD/SOF stack operates at resolutions $\{8,16,32,64\}$ and uses TRELLIS Structured Latent (SLAT) features and the same decoder as TRELLIS-L. SOF is trained on ground-truth domain hierarchies and applied directly to CSD-generated hierarchies at inference.

At inference, Low/High OctGrow use 50/104 total steps with active-domain threshold \(\tau=0.01\), while TRELLIS-L uses its official public checkpoint at 20 ($10+10$), 50 (Low), and 100 (High, our primary reference) steps. All inference hyperparameters (\(\tau\) and step schedules) were selected prior to full training on a held-out HSSD+3D-FUTURE proxy validation set, keeping Toys4K strictly untouched for final reporting; training stopped under fixed compute budgets and all models use final EMA weights without metric-based checkpoint selection. Appendix~\ref{sec:supp-reproducibility} details the sampling schedules, memory use, and implementation. Appendix~\ref{sec:supp-threshold-ablation} examines the effect of the density threshold.

\paragraph{Evaluation protocol.}
We compare with Shap-E~\cite{ShapE}, 3DTopia-XL~\cite{TopiaXL}, LN3Diff~\cite{LN3Diff}, GaussianCube~\cite{GaussianCube}, OctGPT~\cite{OctGPT}, SAR3D~\cite{SAR3D}, and TRELLIS-L~\cite{TRELLIS}.

On Toys4K~\cite{stojanov2021using}, all methods share identical prompt--camera samples and evaluation subsets: 3,179 assets for all rendering metrics and the common 3,162 assets for FD$_P$. We report CLIP~\cite{CLIP}, Fr\'echet/kernel distances (FD/KD)~\cite{FID,KID} from Inception-v3~\cite{InceptionV3} and DINOv2~\cite{DINOv2} features, and PointNet++~\cite{PointNetPP} FD$_P$, with CLIP and KD multiplied by 100. TRELLIS-L and OctGrow use the same SLAT mesh decoder, normalization, and point-sampling settings for FD$_P$.

Primary timings use one H200; parenthesized OctGrow results assign one H200 to each branch. E2E latency spans the input text condition through four \(1024^2\) RGB orbit renders, and generator FLOPs exclude the shared SLAT decoder.

\subsection{Generation Quality and Efficiency}\label{sec:exp-efficiency}

\begin{figure}[!t]
\centering
\includegraphics[width=0.96\columnwidth]{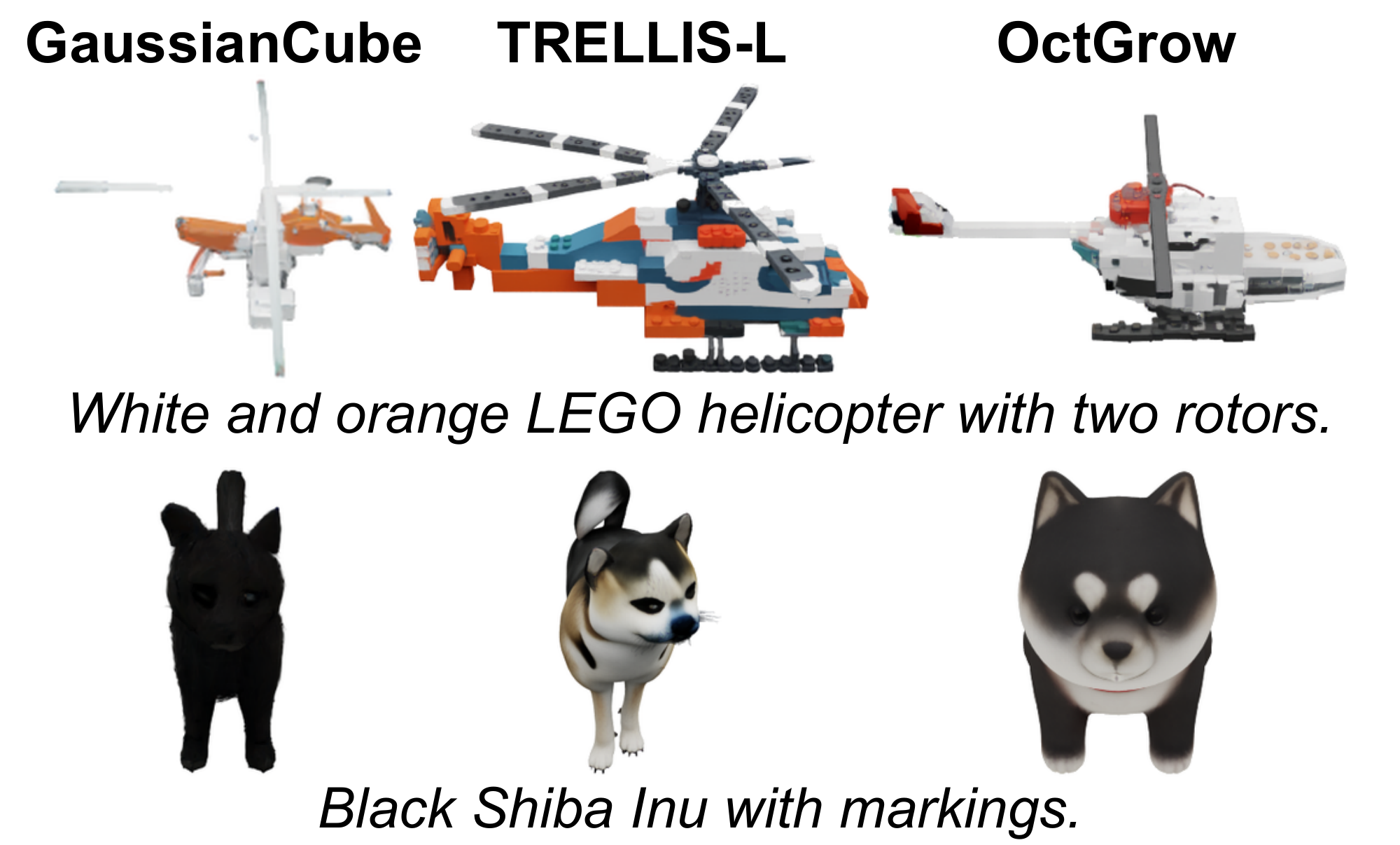}
\caption{Qualitative comparison of rendered 3D assets generated by GaussianCube, TRELLIS-L, and OctGrow$_{\mathrm{High}}$.}
\label{fig:full-qualitative}
\end{figure}

\noindent\textbf{High and compute-matched configurations.}
Table~\ref{tab:main-quality} uses TRELLIS-L$_{\mathrm{High}}$ as our primary reference. OctGrow$_{\mathrm{High}}$ achieves the best FD$_I$, FD$_D$, and KD$_D$ among all methods while remaining close on CLIP and KD$_I$, delivering competitive rendering quality with 80.2\% fewer generator FLOPs (643.19 to 127.13 TFLOPs) and a $2.27\times$ amortized one-GPU E2E speedup at batch size 4 (5.59 to 2.46s; 2.20s on two GPUs), corroborated qualitatively in Figure~\ref{fig:full-qualitative}. Only the 95\% confidence interval for KD$_I$ includes zero (Table~\ref{tab:paired-ci}). At near-equal generator FLOPs, OctGrow$_{\mathrm{High}}$ further outperforms the reduced-step TRELLIS-L$_{10+10}$ baseline across all five rendering metrics, whereas TRELLIS-L$_{10+10}$ achieves lower FD$_P$ and shorter latency.

\begin{table}[!t]
\centering
\small
\begin{tabular*}{\columnwidth}{@{\extracolsep{\fill}}lcc@{}}
\toprule
Metric & $\Delta$ & 95\% CI \\
\midrule
CLIP \(\uparrow\)   & \(-0.39\)  & \([-0.51,\,-0.28]\) \\
FD\(_I\) \(\downarrow\) & \(-0.48\)  & \([-0.59,\,-0.09]\) \\
KD\(_I\) \(\downarrow\) & \(+0.02\)  & \([-0.01,\,+0.03]\) \\
FD\(_D\) \(\downarrow\) & \(-20.68\) & \([-28.94,\,-16.25]\) \\
KD\(_D\) \(\downarrow\) & \(-2.83\)  & \([-3.37,\,-2.26]\) \\
FD\(_P\) \(\downarrow\) & \(+4.36\)  & \([+3.47,\,+5.22]\) \\
\bottomrule
\end{tabular*}
\caption{Fixed-model paired bootstrap 95\% CIs on Toys4K (1,000 resamples). $\Delta$ denotes OctGrow$_{\mathrm{High}}$ minus TRELLIS-L$_{\mathrm{High}}$.}
\label{tab:paired-ci}
\end{table}

\noindent\textbf{Low configuration.}
At 50 total steps, OctGrow$_{\mathrm{Low}}$ stays close to OctGrow$_{\mathrm{High}}$ across rendering metrics (CLIP changes by 0.01 and FD$_I$/FD$_D$ by 0.03/0.12) while halving one-GPU latency to 1.23s (1.08s on two GPUs) and cutting TFLOPs by 40.1\%. At the matched 50-step budget (batch size 4), OctGrow$_{\mathrm{Low}}$ improves four of five rendering metrics over TRELLIS-L$_{\mathrm{Low}}$, cuts FLOPs by 75.9\%, and achieves $2.47\times$/$2.81\times$ one-/two-GPU speedups. OctGrow$_{\mathrm{Low}}$ thus provides a more aggressive efficiency--quality operating point, while OctGrow$_{\mathrm{High}}$ serves as our primary quality-oriented operating point.

\begin{table}[!t]
\centering
\small
\begin{tabular*}{\columnwidth}{@{}r@{\extracolsep{\fill}}c@{\extracolsep{\fill}}c@{\extracolsep{\fill}}c@{\extracolsep{\fill}}c@{}}
\toprule
BS & \multicolumn{3}{c}{OctGrow$_{\mathrm{High}}$} & TRELLIS-L$_{\mathrm{High}}$ \\
\cmidrule(lr){2-4}
& 1-GPU Seq. & 1-GPU Para. & 2-GPUs Para. & 1-GPU \\
\midrule
1  & 7.21 & 7.12 & 6.83 & 7.32 \\
2  & 4.02 & 3.98 & 3.73 & 5.78 \\
4  & 2.68 & 2.46 & 2.20 & 5.59 \\
8  & 1.85 & 1.71 & 1.53 & 5.44 \\
16 & 1.55 & 1.50 & 1.26 & 5.39 \\
\bottomrule
\end{tabular*}
\caption{Amortized E2E latency (s/sample over 128 inputs) across batch sizes and schedules, separating multiscale computation (Seq.) from pipeline-parallel overlap (Para.).}
\label{tab:batch-latency}
\end{table}

\noindent\textbf{Latency, batched throughput, and parallelism.}
Table~\ref{tab:batch-latency} separates single-request latency, batched throughput, and pipeline parallelism. At batch size 1, coarse octree stages contain too few active nodes to amortize kernel-launch overhead, yielding only a modest $1.03\times$ latency speedup over TRELLIS-L$_{\mathrm{High}}$. As batch size grows, arithmetic savings dominate, raising the amortized one-GPU speedup to $2.27\times$ at batch size 4 and $3.59\times$ at batch size 16 ($4.28\times$ on two GPUs). Comparing sequential and parallel schedules at batch size 4 confirms that multiscale sparse computation drives the main speedup ($2.09\times$ sequentially, 5.59 to 2.68s); single-GPU pipeline-parallel overlap contributes an additional 8.2\% reduction (2.68 to 2.46s), and assigning one GPU per branch eliminates contention for a further 10.6\% reduction (2.46 to 2.20s; 17.9\% combined over sequential one-GPU execution).

\noindent\textbf{Geometry fidelity and coverage--efficiency trade-off.}
Despite competitive rendering metrics, OctGrow$_{\mathrm{High}}$ exhibits higher PointNet++ FD$_P$ than TRELLIS-L$_{\mathrm{High}}$ (12.57 vs.\ 8.21, $+53\%$; Low: 13.31 vs.\ 8.01). On ground-truth domains (Table~\ref{tab:oracle-flow-ablation}), SOF and single-scale latent flow yield similar FD$_P$ values (7.77 and 7.85, respectively). In the full-system comparison, OctGrow and TRELLIS-L have similar feature-space Precision (85.0\% and 86.0\%), while OctGrow has lower Coverage (71.5\% vs.\ 77.2\%). This pattern is consistent with the two generative formulations capturing the 3D shape distribution differently, without ruling out local geometry errors or domain shift. OctGrow therefore trades some 3D geometric coverage for substantial sparse-domain FLOP and batched-throughput gains.

\begin{table}[!t]
\centering
\small
\begin{tabular*}{\columnwidth}{@{}l@{\extracolsep{\fill}}c@{\extracolsep{\fill}}c@{\extracolsep{\fill}}c@{\extracolsep{\fill}}c@{\extracolsep{\fill}}c@{}}
\toprule
Method & FD$_I$ $\downarrow$ & CLIP $\uparrow$ & FD$_P$ $\downarrow$ & Lat. (s) $\downarrow$ & TFLOPs $\downarrow$ \\
\midrule
Structured Latent & 15.18 & 25.29 & 7.85 & 2.30 & 141.04 \\
SOF$^{\mathrm{i.i.d.}}$ & 16.07 & 24.83 & 8.04 & 1.70 & 30.14 \\
Sparse Octree Flow & 14.84 & 25.43 & 7.77 & 1.70 & 30.14 \\
\midrule
TRELLIS-L$_{\mathrm{High}}$ & 20.14 & 24.92 & 8.21 & 5.59 & 643.19 \\
OctGrow$_{\mathrm{High}}$ & 19.66 & 24.53 & 12.57 & 2.46 & 127.13 \\
\bottomrule
\end{tabular*}
\caption{SOF analysis on ground-truth domains (upper) and complete systems on generated domains (lower); latency is per sample at batch size 4. SOF$^{\mathrm{i.i.d.}}$ replaces negatively correlated group innovation with i.i.d. Gaussian noise only at inference.}
\label{tab:oracle-flow-ablation}
\end{table}

\subsection{Ablation Study}\label{sec:exp-ablation}

\noindent\textbf{Full-scale component analysis.}
Table~\ref{tab:oracle-flow-ablation} isolates SOF on ground-truth domains before evaluating the complete system on CSD-generated domains. Relative to single-scale latent flow matching, SOF cuts node-latent TFLOPs by 78.6\% and latency by 26.1\% while slightly improving quality. At identical compute, covariance-matched re-noising outperforms i.i.d.\ inference noise (SOF$^{\mathrm{i.i.d.}}$). Because SOF$^{\mathrm{i.i.d.}}$ alters re-noising only at inference without retraining, this ablation specifically isolates train--test boundary consistency under our fixed probability path---preventing uncanceled parent-copying correlations from accumulating mismatch across scales---rather than comparing against a separately retrained i.i.d.\ transition. Moving from ground-truth to CSD-generated hierarchies preserves competitive rendering quality without SOF retraining, though this full-system comparison does not separately isolate CSD domain errors from geometry--latent mismatch.

\begin{figure}[!t]
\centering
\includegraphics[width=0.96\columnwidth]{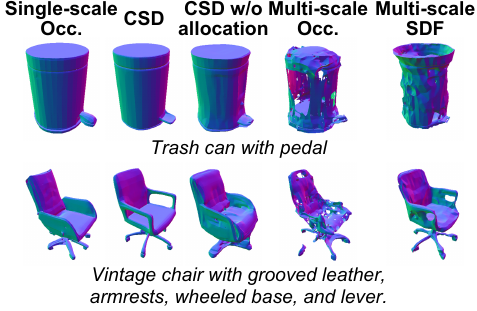}
\caption{Qualitative comparison of geometry representations.}
\label{fig:geometry-ablation}
\end{figure}

\begin{table}[!t]
\centering
\small
\begin{tabular}{@{}lcccc@{}}
\toprule
& \multicolumn{3}{c}{Rendering quality} & Geometry \\
\cmidrule(lr){2-4}\cmidrule(l){5-5}
Geometry repr. & CLIP $\uparrow$ & KD$_I$ $\downarrow$ & FD$_I$ $\downarrow$ & FD$_P$ $\downarrow$ \\
\midrule
\multicolumn{5}{l}{\emph{Non-multiscale reference}} \\
Single-scale Occ. & 22.96 & 0.27 & 37.48 & 9.46 \\
\midrule
\multicolumn{5}{l}{\emph{Multiscale representations}} \\
CSD & \textbf{22.79} & \textbf{0.22} & \textbf{38.19} & \textbf{12.16} \\
CSD w/o allocation & 20.95 & 1.06 & 53.88 & 14.07 \\
Multi-scale Occ. & 20.35 & 1.41 & 59.92 & 16.75 \\
Multi-scale SDF & 20.10 & 1.98 & 67.36 & 26.11 \\
\bottomrule
\end{tabular}
\caption{Quantitative geometry-representation ablation. Bold indicates the best result among multiscale representations.}
\label{tab:geometry-ablation}
\end{table}

\noindent\textbf{Geometry-representation ablation.}
To isolate representation effects, all variants share a 170M-parameter scale-conditioned architecture, formed by reducing only the channel widths and layer counts of the full-scale geometry generator; conditioning and optimization are fixed. We use a 15.5K-asset HSSD/3D-FUTURE hybrid with a 9:1 train/evaluation split. Single-scale occupancy generates the final-resolution active set as the non-multiscale reference. All other variants share one multiscale pipeline: CSD represents conservative density and explicit child allocation; CSD without allocation retains density but removes the allocation prior; multiscale occupancy predicts binary occupancy; and multiscale SDF predicts signed distances at voxel centers.

Among the multiscale representations, CSD achieves the best results across all rendering and geometry metrics. Relative to CSD without allocation, CSD improves CLIP by 1.84 and reduces KD$_I$ and FD$_I$ by 79.2\% and 29.1\%, respectively, demonstrating the value of explicit parent-to-child allocation. CSD also substantially outperforms multiscale occupancy and SDF; Figure~\ref{fig:geometry-ablation} shows that their underdetermined or inconsistent cross-scale transitions manifest as holes, fragmentation, and geometric distortion. Relative to the non-multiscale occupancy reference, CSD closely matches rendering quality (lower KD$_I$, comparable CLIP and FD$_I$) while single-scale occupancy retains lower FD$_P$ (9.46 vs.\ 12.16). Accordingly, our CSD advantage holds specifically among the tested multiscale representations: these results support coarsening-consistent density targets paired with explicit hierarchical allocation guidance (applied as a soft prior during inference), rather than isolating strictly enforced conservation alone.

\section{Conclusion}

OctGrow reformulates 3D generation as scale-aligned geometry refinement and node-latent transport over growing sparse octrees. CSD and SOF align hierarchical domain construction with cardinality-aware latent probability paths, substantially reducing generator FLOPs and batched end-to-end latency while maintaining competitive rendering quality. Key limitations include lower feature-space geometric coverage and higher FD$_P$ reflecting differences in the induced 3D shape distribution, modest single-request latency gains, and evaluation restricted to Toys4K at $64^3$ latent resolution; improving multiscale geometric coverage and higher-resolution scaling remain promising future directions.

\section*{Acknowledgments}

This work was supported in part by the National Natural Science Foundation of China (NSFC) under Grant No. 52402504.

\bibliography{references}

\clearpage
\appendix

\section{Additional Method and Theoretical Details}
\label{sec:supp-method}

\subsection{Node-Latent Generation: Sparsity-Aware Re-Noising}
\label{sec:supp-renoising}

\paragraph{Purpose and scope.}
At the transition from level \(k\) to level \(k+1\), geometry has revealed the
next sparse domain \(\mathcal{D}_{k+1}\).  For each \(v\in\mathcal{D}_k\), let
\[
S_v=\mathcal{C}(v)\cap\mathcal{D}_{k+1},
\qquad n_v=|S_v|,
\]
be its instantiated subset of eight spatially labeled candidate children.  We
prove that, conditional on every realized domain hierarchy, the sparse
transition in the main paper has exactly the prescribed next-stage boundary
law:
\begin{equation}
\begin{aligned}
a_k\mathcal{U}(\mathbf{F}_k^{\mathrm{out}})
+b_k\Xi_{k+1}
\overset{d}{=}\;&
t_{k+1}^{\mathrm{in}}\mathcal{U}(\mathbf{F}_k^\star)\\
&+(1-t_{k+1}^{\mathrm{in}})\epsilon_{k+1},
\end{aligned}
\label{eq:supp-stage-boundary-target}
\end{equation}
where \(\epsilon_{k+1}\) is an i.i.d.\ standard Gaussian field on
\(\mathcal{D}_{k+1}\).  The nontrivial step is to generate corrective
re-noising variables only on \(S_v\) without changing the joint law inherited
from the fixed eight-child reference.  Enforcing a zero-sum constraint only
on \(S_v\) would instead define a different law.

We apply PyramidFlow's Gaussian boundary-matching construction for zero-order
upsampling~\cite{PyramidFlow} to the fixed eight-child blocks of an octree;
the resulting schedule and coefficients \(a_k,b_k\) are given in the main
paper.  Conditioned on the realized \(S_v\), fresh standard Gaussian
variables are drawn independently of the propagated
\(\mathbf{F}_k^{\mathrm{out}}\) and independently across parents.  We
suppress latent dimensionality because the sibling-wise argument applies
elementwise.

\paragraph{Eight-child full-group reference.}
Following the main paper, \(\xi_i\) is the unscaled re-noising variable of a
retained child; \(\xi_i^{\mathrm{ref}}\) denotes only the corresponding
fixed-reference coordinate in this proof.  With \(\gamma=1/7\), its
permutation-symmetric, unit-variance joint law is
\begin{equation}
\begin{aligned}
\boldsymbol{\xi}^{\mathrm{ref}}_{\mathcal{C}(v)}
&\sim
\mathcal{N}\!\left(\mathbf{0},\Sigma_{\mathcal{C}(v)}\right),\\
\Sigma_{\mathcal{C}(v)}
&=
(1+\gamma)I_8
-\gamma\ones_8\ones_8^\top\\
&=
\frac{8}{7}I_8-\frac{1}{7}\ones_8\ones_8^\top .
\end{aligned}
\label{eq:supp-compact-full-reference}
\end{equation}
Here \(I_m\) is the identity over \(m\) sibling indices and \(\ones_m\) the
length-\(m\) all-ones vector.  This reference has unit marginal variance,
sibling covariance \(-1/7\), and
\(\sum_{i\in\mathcal{C}(v)}\xi_i^{\mathrm{ref}}=0\) almost surely.  Combined with
\(a_k,b_k\) in the main-paper cross-scale transition, it is the
eight-child specialization of PyramidFlow's blockwise boundary-matching
construction.

\paragraph{Lemma 1 (exact retained-child marginal).}
Let \(\boldsymbol{\xi}^{\mathrm{ref}}_{S_v}\) be the \(S_v\)-indexed
coordinates of the full reference, and let
\(\boldsymbol{\xi}_{S_v}=(\xi_i)_{i\in S_v}\) be the direct sparse sample.
For every realized \(S_v\) with \(n_v\geq1\),
\begin{equation}
\begin{aligned}
\boldsymbol{\xi}_{S_v}
&\overset{d}{=}
\boldsymbol{\xi}^{\mathrm{ref}}_{S_v},\\
\boldsymbol{\xi}^{\mathrm{ref}}_{S_v}
&\sim
\mathcal{N}\!\left(\mathbf{0},\Sigma_{S_v}\right),\\
\Sigma_{S_v}
&=
\frac{8}{7}I_{n_v}
-\frac{1}{7}\ones_{n_v}\ones_{n_v}^{\top}.
\end{aligned}
\label{eq:supp-compact-coordinate-marginal}
\end{equation}
Thus the direct sparse sampler preserves the complete retained-child joint
law, not only the marginal variance of each child.

\paragraph{Proof.}
The covariance \(\Sigma_{S_v}\) in
Equation~\eqref{eq:supp-compact-coordinate-marginal} is the principal
submatrix of \(\Sigma_{\mathcal{C}(v)}\) indexed by \(S_v\).  To sample it
without instantiating the other children, draw
\(e_i\overset{\mathrm{i.i.d.}}{\sim}\mathcal{N}(0,1)\) for \(i\in S_v\),
define
\(\bar e_v=n_v^{-1}\sum_{i\in S_v}e_i\), and set
\begin{equation}
\xi_i
=
\sqrt{1+\gamma}\,(e_i-\bar e_v)
+
\sqrt{1-(n_v-1)\gamma}\,\bar e_v,
\qquad i\in S_v.
\label{eq:supp-compact-sampler}
\end{equation}
The elementary covariance identities, where \(\delta_{ij}\) is the
Kronecker delta,
\begin{equation}
\begin{aligned}
\operatorname{Cov}(e_i-\bar e_v,e_j-\bar e_v)
&=\delta_{ij}-\frac{1}{n_v},\\
\operatorname{Var}(\bar e_v)&=\frac{1}{n_v},\\
\operatorname{Cov}(e_i-\bar e_v,\bar e_v)&=0
\end{aligned}
\label{eq:supp-sampler-components}
\end{equation}
give
\(\operatorname{Cov}(\xi_i,\xi_j)
=(1+\gamma)\delta_{ij}-\gamma\), which equals \(1\) for \(i=j\) and
\(-1/7\) otherwise.  Therefore
\(\boldsymbol{\xi}_{S_v}\) and
\(\boldsymbol{\xi}^{\mathrm{ref}}_{S_v}\) are zero-mean Gaussian vectors with
the same covariance, proving their equality in distribution.  Their
collection over all retained child groups is \(\Xi_{k+1}\) in the main paper.

\paragraph{Proposition 1 (sparse stage-boundary preservation).}
Suppose that \(\mathbf{F}_k^{\mathrm{out}}\) follows the prescribed stage-\(k\)
output boundary in the main paper.  For every realized
\(\mathcal{D}_{k+1}\), independently applying the sampler in
Equation~\eqref{eq:supp-compact-sampler} to its retained child groups makes
the cross-scale transition satisfy
Equation~\eqref{eq:supp-stage-boundary-target}.

\paragraph{Proof.}
At the prescribed output boundary,
\(\mathbf{F}_k^{\mathrm{out}}
=t_k^{\mathrm{out}}\mathbf{F}_k^\star
+(1-t_k^{\mathrm{out}})\epsilon_k\).
Because
\(a_k=t_{k+1}^{\mathrm{in}}/t_k^{\mathrm{out}}\), the copied signal has
coefficient \(t_{k+1}^{\mathrm{in}}\).  For a retained child \(i\) of parent
\(v\), the remaining noise is
\[
\eta_i=c_k\epsilon_{k,v}+b_k\xi_i,
\qquad
c_k=a_k(1-t_k^{\mathrm{out}}),
\]
where \(\epsilon_{k,v}\) denotes the coordinate of \(\epsilon_k\) at parent
\(v\).
The eight-child schedule and coefficients in the main paper give
\[
c_k=\frac{1-t_{k+1}^{\mathrm{in}}}{\sqrt{8}},
\qquad
b_k=\sqrt{\frac{7}{8}}\,(1-t_{k+1}^{\mathrm{in}}).
\]
Lemma~1 and independence of the two terms therefore yield
\begin{equation}
\begin{aligned}
\operatorname{Var}(\eta_i)
&=c_k^2+b_k^2=(1-t_{k+1}^{\mathrm{in}})^2,\\
\operatorname{Cov}(\eta_i,\eta_j)
&=c_k^2-\frac{b_k^2}{7}=0,
\qquad i\neq j,
\end{aligned}
\label{eq:supp-boundary-cancellation}
\end{equation}
for retained siblings.  Variables belonging to different parents are also
independent.  Hence the jointly Gaussian field
\((\eta_i)_{i\in\mathcal{D}_{k+1}}\) has the same law as
\((1-t_{k+1}^{\mathrm{in}})\epsilon_{k+1}\), proving
Equation~\eqref{eq:supp-stage-boundary-target}.

\paragraph{Consistency and boundary cases.}
Because every retained law is a principal marginal of the same fixed
eight-child reference, any nested sets
\(S_v\subseteq T_v\subseteq\mathcal{C}(v)\) satisfy
\begin{equation}
\Sigma_{T_v}[S_v,S_v]=\Sigma_{S_v},
\qquad
\operatorname{Var}\!\left(
\sum_{i\in S_v}\xi_i
\right)
=
\frac{n_v(8-n_v)}{7}.
\label{eq:supp-compact-consistency}
\end{equation}
Here \(\Sigma_{T_v}\) is defined as in
Equation~\eqref{eq:supp-compact-coordinate-marginal}, and the brackets select
its \(S_v\)-indexed principal submatrix.
The first identity is projective consistency: sampling on \(T_v\) and
discarding \(T_v\setminus S_v\) gives the same law as sampling directly on
\(S_v\).  The second identity shows why only the complete group is zero-sum.
For \(n_v=0\), no variable is instantiated; for \(n_v=1\),
Equation~\eqref{eq:supp-compact-sampler} gives
\(\xi_1=e_1\); and for \(n_v=8\), its group-mean coefficient
vanishes and the full zero-sum reference is recovered.  Replacing the fixed
eight-child reference by an \(n_v\)-child zero-sum construction would
therefore define a different, non-projectively-consistent process rather than
the required retained marginal.

\paragraph{Implication for Sparse Octree Flow.}
The \(n_v\)-dependent factorization is thus not an approximation to
full-child re-noising: for every realized \(S_v\), it directly samples the
exact marginal of the fixed eight-child reference, and Proposition~1 proves
the resulting boundary match on \(\mathcal{D}_{k+1}\) without instantiating
unretained children.  In contrast, replacing the corrective variables by
i.i.d.\ noise would leave sibling covariance
\(c_k^2=(1-t_{k+1}^{\mathrm{in}})^2/8>0\) after parent copying, even though
each child's marginal variance remains correct.  This is the boundary mismatch
isolated by the
SOF\(^{\mathrm{i.i.d.}}\) ablation in the main paper.  Recursively applying
Proposition~1 across scale transitions gives the distributionally continuous
multiscale path claimed for Sparse Octree Flow.

\begin{figure}[t]
\small
\hrule
\smallskip
\refstepcounter{algorithm}
\noindent\textbf{Algorithm \thealgorithm}\quad
Same-batch, dual-process OctGrow inference.  The worker processes run
concurrently after launch, but the first blocking read makes the coarsest CSD
stage a serial prefix.
\label{alg:supp-pipeline}
\begin{algorithmic}[1]
\REQUIRE condition batch \(c\), seed list \(s\), levels \(0{:}K\),
FIFO domain queue \(Q_{\mathcal D}\)
\STATE \textbf{Initialize:}
\(\mathcal{D}_0\leftarrow\) fixed full coarse grid
\STATE \(\mathbf{F}_0^{\mathrm{in}}\leftarrow\epsilon_0,\quad
\epsilon_0\sim\mathcal{N}(\mathbf{0},I)\) on \(\mathcal{D}_0\)
\STATE \textbf{Coordinator:} launch both workers on \((c,s)\)
\STATE \textbf{Geometry worker (concurrent):}
\STATE \(\mathbf{G}_0\leftarrow
\textsc{CSDStage}(c,0,\mathcal{D}_0)\)
\STATE \(Q_{\mathcal D}.\textsc{Put}(\mathcal{D}_0)\)
\COMMENT{publish only after \(\mathbf{G}_0\) is ready}
\FOR{\(k=1,\ldots,K\)}
    \STATE \(\mathbf{G}_k\leftarrow
    \textsc{CSDStage}(c,k,\mathcal{C}(\mathcal{D}_{k-1}),
    \mathbf{G}_{k-1})\)
    \STATE \(\mathcal{D}_k\leftarrow
    \textsc{ActiveDomain}(\mathbf{G}_k;\tau)\)
    \STATE \(Q_{\mathcal D}.\textsc{Put}(\mathcal{D}_k)\)
\ENDFOR
\STATE \textbf{Node-latent worker (concurrent):}
\STATE \(\mathcal{D}_0\leftarrow
Q_{\mathcal D}.\textsc{Get}()\)
\COMMENT{blocking until \(\mathbf{G}_0\) is ready}
\STATE \(\mathbf{F}_0^{\mathrm{out}}\leftarrow
\textsc{SOFStage}(c,0,\mathcal{D}_0,\mathbf{F}_0^{\mathrm{in}})\)
\FOR{\(k=1,\ldots,K\)}
    \STATE \(\mathcal{D}_k\leftarrow
    Q_{\mathcal D}.\textsc{Get}()\) \COMMENT{blocking}
    \STATE \(\Xi_k\leftarrow
    \textsc{SparseRenoise}(\mathcal{D}_k)\)
    \STATE \(\mathbf{F}_k^{\mathrm{in}}\leftarrow
    a_{k-1}\mathcal{U}(\mathbf{F}_{k-1}^{\mathrm{out}})
    +b_{k-1}\Xi_k\)
    \STATE \(\mathbf{F}_k^{\mathrm{out}}\leftarrow
    \textsc{SOFStage}(c,k,\mathcal{D}_k,\mathbf{F}_k^{\mathrm{in}})\)
\ENDFOR
\STATE \textbf{Return} \(\textsc{Decode}(\mathcal{D}_K,
\mathbf{F}_K^{\mathrm{out}})\)
\end{algorithmic}
\hrule
\end{figure}

\subsection{Joint Pipeline-Parallel Inference}
\label{sec:supp-pipeline}

\paragraph{Execution unit and worker roles.}
We realize the schedule in the main paper with two persistent worker
processes, either sharing one GPU or assigned to one GPU each.  For each input
batch, the coordinator dispatches the same condition and seed lists to a
geometry worker and a node-latent worker.  The geometry worker resolves the CSD
hierarchy from coarse to fine and publishes each domain
\(\mathcal{D}_k\), \(k=0,\ldots,K\), through a FIFO domain queue.  Although
\(\mathcal{D}_0\) is a fixed full coarse grid, it is published only after the
coarsest geometry field \(\mathbf{G}_0\) has been resolved; its publication
therefore also serves as the readiness signal that starts node-latent
generation.  The node-latent worker consumes the domains in order.
Algorithm~\ref{alg:supp-pipeline} gives the process-level realization of the
recurrence described in the main paper.

\begin{figure*}[t]
\centering
\includegraphics[width=0.96\textwidth]{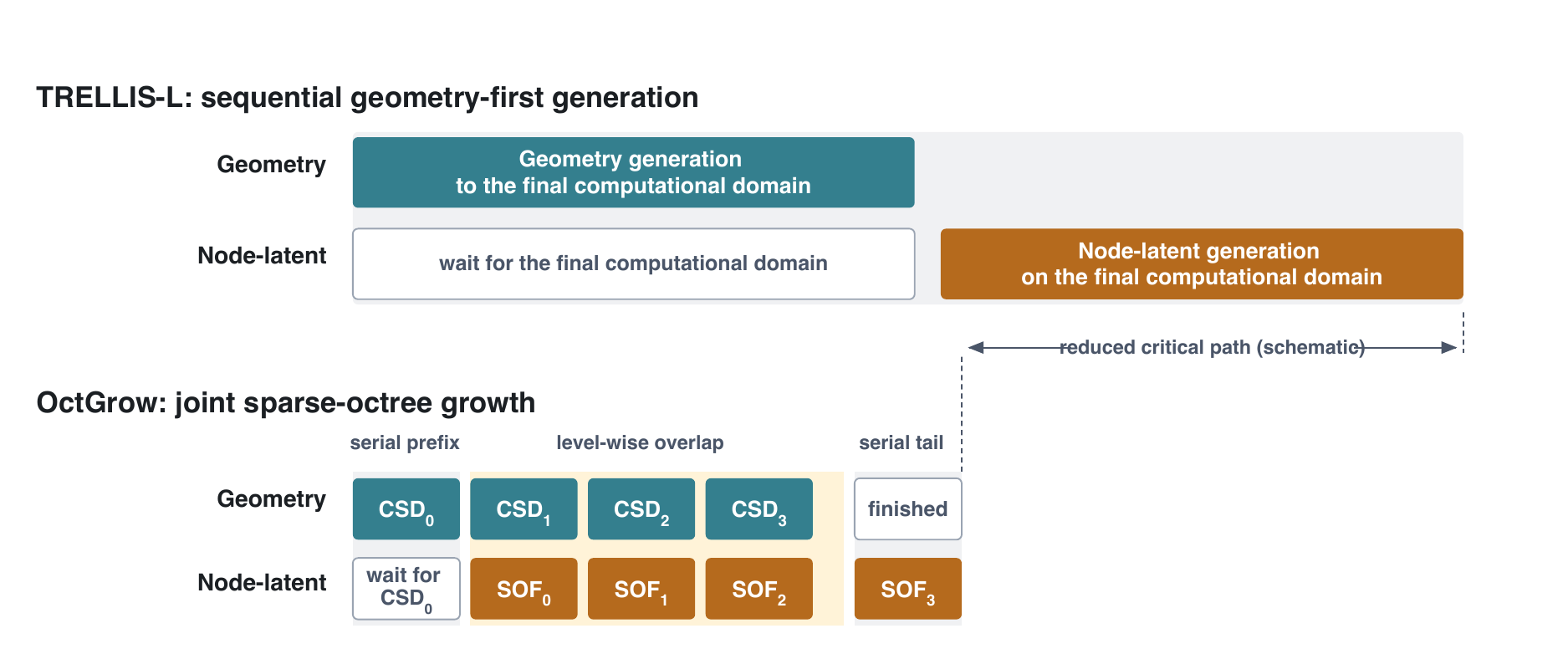}
\caption{Schematic comparison of inference dependencies.  A sequential
geometry-first TRELLIS-L pipeline must resolve the final computational domain
before node-latent generation can begin.  OctGrow instead incurs the coarsest
CSD stage as a serial prefix, overlaps next-level CSD generation with
current-level SOF, and ends with the terminal SOF stage as a serial tail.  Block
lengths schematically indicate relative computational spans rather than a
fixed sampling configuration or proportional wall-clock duration.  The
resulting critical-path reduction is qualitative; measured latency differences
are reported in
Figure~\ref{fig:supp-batch-latency} and
Table~\ref{tab:batch-latency}.}
\label{fig:supp-pipeline-schedule}
\end{figure*}

\noindent
\textsc{ActiveDomain} extracts the density component of \(\mathbf{G}_k\) and
applies the thresholding rule defined in the main paper.
\textsc{SparseRenoise} samples \(\Xi_k\) with the sparsity-aware re-noising
rule in Equation~\eqref{eq:supp-compact-sampler}.
Figure~\ref{fig:supp-pipeline-schedule} summarizes the resulting dependency
structure and critical path.

\paragraph{Dependency semantics.}
The queue implements a one-way producer--consumer dependency rather than a
global barrier.  The first queue read is a special case: the node-latent worker
waits while the geometry worker generates \(\mathbf{G}_0\), so no SOF stage can
overlap with the coarsest CSD stage.  After publishing \(\mathcal{D}_0\), the
geometry worker can immediately begin level \(1\) while the node-latent worker
begins level \(0\).  The same producer--consumer pattern then continues across
levels.  A read of \(\mathcal{D}_k\), \(k\geq1\), returns immediately if the
domain has already been published and otherwise blocks until the geometry
worker finishes that level.  Because the node-latent worker already owns
\(\mathbf{F}_{k-1}^{\mathrm{out}}\), receiving \(\mathcal{D}_k\) provides the
remaining input needed for the cross-scale transition.  Thus, the
``synchronization'' in the main-paper recurrence is an availability condition,
not a two-way inter-process synchronization point.

\paragraph{Stage boundaries and batching.}
Each worker calls a device synchronization immediately before and after every
measured stage.  We do not use CUDA events: cross-process readiness is
communicated through the CPU-side domain queue and its blocking
\textsc{Get}.  The overlap is entirely within one input batch---while the
node-latent worker processes level \(k\), the geometry worker may process
level \(k+1\).  It is not a micro-batch pipeline: the coordinator waits for
the current terminal node-latent result before submitting the next batch.
The sequential scheduling baseline uses the same checkpoints, conditions,
seeds, step allocations, and batch composition, but completes the geometry
hierarchy before starting node-latent generation; consequently, the
comparison changes execution order rather than the generative computation.

\section{Reproducibility and Implementation Details}
\label{sec:supp-reproducibility}

\subsection{Data Provenance and Target Construction}
\label{sec:supp-data}

\paragraph{Realized training corpus.}
We follow the public TRELLIS data-preparation pipeline~\cite{TRELLIS} and use
the successfully processed assets from ObjaverseXL~\cite{deitke2023objaverse},
ABO~\cite{collins2022abo}, HSSD~\cite{khanna2024habitat}, and
3D-FUTURE~\cite{fu20213d}.  No private dataset is introduced.  Toys4K is reserved strictly for final test evaluation and is never used for training or hyperparameter tuning.  Inference hyperparameters (the active-domain threshold \(\tau\) and step allocations) were selected prior to full-scale training in a separate proxy experiment using a held-out HSSD+3D-FUTURE validation split.  For full-scale training, all successfully processed assets from HSSD and 3D-FUTURE are included in the training pool; Table~\ref{tab:supp-data-counts} reports the
realized local populations after processing, rather than the nominal sizes of
the source datasets.  The CSD VAE can use every valid CSD artifact; the two
text-conditioned generators additionally require a nonempty caption.  SOF
also requires a valid structured latent with at most \(32{,}768\) active
voxels.  Malformed or placeholder records are skipped by the data loader.

\begin{center}
\begin{minipage}{0.99\columnwidth}
\centering
\scriptsize
\setlength{\tabcolsep}{2.6pt}
\begin{tabular}{@{}lrrrr@{}}
\toprule
Source & CSD & CSD+Text & SLAT & SLAT+Text \\
\midrule
ObjaverseXL & 215{,}900 & 214{,}475 & 212{,}773 & 211{,}364 \\
ABO         &   4{,}485 &   4{,}390 &   4{,}163 &   4{,}073 \\
HSSD        &   6{,}669 &   6{,}661 &   6{,}477 &   6{,}468 \\
3D-FUTURE   &   9{,}471 &   9{,}291 &   9{,}019 &   8{,}852 \\
\midrule
Total       & 236{,}525 & 234{,}817 & 232{,}432 & 230{,}757 \\
\bottomrule
\end{tabular}
\captionof{table}{Numbers of successfully processed training artifacts. ``Text''
additionally requires a nonempty caption.}
\label{tab:supp-data-counts}
\end{minipage}
\end{center}

\paragraph{Mesh normalization and filtering.}
Each asset is imported into Blender, with hidden scene elements removed and
multiple roots grouped under a common transform.  We compute the world-space
axis-aligned bounding box, translate its center to the origin, and uniformly
scale by the reciprocal of its longest side.  The normalized asset therefore
preserves aspect ratio and lies in \([-0.5,0.5]^3\).  Visible objects are
converted to meshes, non-triangular faces are triangulated, and degenerate
triangles with area at most \(10^{-12}\) are removed.  We retain artifacts
whose preprocessing succeeds and whose aesthetic score is at least \(4.5\).

\paragraph{CSD targets.}
At the finest resolution \(R=64\), every triangle is clipped against each
overlapping half-open voxel and the clipped areas are accumulated to compute
\(\rho_v=\operatorname{Area}(\mathcal{S}\cap v)/h^3\), where \(h=1/R\).
The \(32^3,16^3,\) and \(8^3\) fields are constructed bottom-up by
\(2\times2\times2\) average pooling, which enforces the aggregation identity
in the main paper up to floating-point error.  For every nonempty parent, the
stored allocation target is
\(\alpha_{u|v}=\log(\pi_{u|v}+10^{-8})\), with
\(\pi_{u|v}=\rho_u/\sum_{u'\in\mathcal{C}(v)}\rho_{u'}\); all eight logits are
zero for an empty parent.  Density is stored as \(\log(1+\rho)\).
Occupancy supervision uses
\(\rho_v^{\mathrm{surf}}=\rho_v/R>0.1\).  This training target is distinct
from the inference-time domain threshold \(\tau=0.01\).

\subsection{Model Architectures and Objectives}
\label{sec:supp-architectures}

\paragraph{CSD VAE.}
One scale-conditioned dense 3D convolutional VAE is shared by CSD resolutions
\(\{8,16,32,64\}\).  Its nine input channels contain
\([\log(1+\rho),\boldsymbol{\alpha}]\).  The encoder uses widths
\([32,128,512]\), two scale-modulated residual blocks per width, two
512-channel middle blocks, and a spatial downsampling factor of four.  Its
64-channel output parameterizes a 32-channel diagonal-Gaussian latent.  The
mirrored decoder uses 3D pixel-shuffle upsampling and predicts one density
preactivation and eight allocation logits; a softplus constrains the decoded
log-density to be nonnegative.  The encoder and decoder contain
61.31M and 75.23M parameters, respectively.

For one randomly sampled scale, the objective is
\begin{equation}
\begin{split}
\mathcal{L}_{\mathrm{VAE}}
={}&\mathcal{L}_{\rho}
+0.25\mathcal{L}_{\mathrm{occ}}
+\mathcal{L}_{\alpha}
+0.01\mathcal{L}_{\mathrm{KL}}\\
&+\lambda_{\mathrm{child},k}
\mathcal{L}_{\mathrm{child\mbox{-}occ}} .
\end{split}
\label{eq:supp-vae-objective}
\end{equation}
\(\mathcal{L}_{\rho}\) is an \(L_1\) loss in log-density space, with the
mean over empty voxels weighted by \(0.1\); \(\mathcal{L}_{\mathrm{occ}}\)
is class-balanced binary cross-entropy with positive weight capped at 32;
and \(\mathcal{L}_{\alpha}\) is soft cross-entropy on voxels whose target
log-density exceeds \(0.001\).  The child-occupancy weights at parent
resolutions \(8,16,32\) are \(0.10,0.18,0.25\), respectively.  Scale
sampling weights \([1,1,1.25,2]\) give probabilities
\([0.1905,0.1905,0.2381,0.3810]\).

\paragraph{CSD generator.}
The shared CSD flow model has 546.54M parameters, latent width 1024, 24
transformer blocks, 16 attention heads of width 64, an MLP ratio of four,
and 32 input/output channels.  It operates on latent resolutions
\(\{2,4,8,16\}\), uses a learned scale condition and 768-dimensional text
features, and receives the decoded parent-density prior at every
noncoarsest scale.  Each microbatch samples a scale uniformly.  We draw
\(z\sim\mathcal{N}(0,1)\), set \(t=\operatorname{sigmoid}(z)\), and train
with unweighted velocity MSE using \(\sigma_{\min}=10^{-5}\).  To improve
robustness to generated parent states, the parent latent used to construct
the density prior is perturbed by Gaussian noise: its standard deviation is
zero for the first 5K steps, increases linearly to \(0.3\) between 5K and
20K steps, and remains \(0.3\) thereafter.

\paragraph{SOF node-latent generator.}
The shared sparse denoiser has 590.74M parameters, eight input/output
channels, width 1024, 24 transformer blocks, 16 attention heads, an MLP
ratio of four, absolute positional embeddings, and two 128-channel sparse
I/O residual blocks.  It operates on sparse resolutions
\(\{8,16,32,64\}\).  A stage is sampled per microbatch with probabilities
\([0.044554,0.295285,0.462004,0.198157]\); a local time is then sampled
uniformly from a 1,000-point grid, and the model is trained with unweighted
velocity MSE on that stage's straight path.  The cross-scale transition uses
the zero-order parent-copying operator \(\mathcal{U}\) defined in the main
paper and the sparsity-aware innovation derived in
Section~\ref{sec:supp-renoising}.

\subsection{Optimization and Distributed Training}
\label{sec:supp-training}

Both generators use a frozen CLIP text encoder~\cite{CLIP} with a maximum
sequence length of 77.  The complete text condition is replaced by the
empty-text embedding independently with probability \(0.1\).  SOF targets
and final asset decoding use the structured-latent encoder and decoders
introduced by TRELLIS~\cite{TRELLIS}.
Table~\ref{tab:supp-training-settings} summarizes the training budgets and
batch configuration.

\begin{table}[t]
\centering
\scriptsize
\setlength{\tabcolsep}{2.4pt}
\begin{tabular}{@{}lrrrrr@{}}
\toprule
Component & GPUs & Max steps & /GPU & Batch & LR \\
\midrule
CSD VAE & 64 & 400K & 128 & 8192 & \(5{\times}10^{-4}\) \\
CSD flow & 64 & 400K &  64 & 4096 & \(4{\times}10^{-4}\) \\
SOF      & 32 & 400K &  16 &  512 & \(1{\times}10^{-4}\) \\
\bottomrule
\end{tabular}
\caption{Training budgets and batch configuration.  All components use a
maximum budget of 400K steps and stop under compute limits, using final EMA
weights without metric-based checkpoint selection.  ``Batch'' is the global
batch size; there is no gradient accumulation.}
\label{tab:supp-training-settings}
\end{table}

All components are trained on NVIDIA H200 GPUs with AdamW,
\(\beta=(0.9,0.999)\), \(\epsilon=10^{-8}\), and zero weight decay.
Computation uses BF16 with flattened FP32 master parameters.  The learning
rate is constant, with no optimizer warmup or scheduler.  We maintain an EMA
with decay \(0.9999\) and use adaptive gradient clipping with maximum norm
1.0 at the running 95th percentile.  Training uses one process per GPU,
PyTorch DistributedDataParallel over NCCL, 128 MB communication buckets,
and rank- and worker-sharded WebDataset iteration.  Learning rates, batch
sizes, and other optimizer choices were not exhaustively swept.  Training stopped early under fixed compute limits; all reported results use the final EMA checkpoints without metric-based checkpoint selection.

\subsection{Inference Configuration}
\label{sec:supp-inference-settings}

We sample from the \(0.9999\)-EMA checkpoints.  Both flow models use explicit
Euler integration.  The Low configuration allocates \([18,2,2,3]\) CSD steps
and \([5,5,7,8]\) SOF steps, for 50 steps in total.  The High configuration
allocates \([44,2,4,4]\) CSD steps and \([15,15,10,10]\) SOF steps, for 104
steps in total.
At every CSD level, the decoded density and allocation produce the next-scale
prior \(8\widehat{\rho}_v
\operatorname{softmax}(\widehat{\boldsymbol{\alpha}}_v)\).  The active domain uses \(\tau=0.01\), enforcing structural parent--child consistency (\(\mathcal{D}_k\subseteq\mathcal{C}(\mathcal{D}_{k-1})\)) while allowing predicted next-scale densities to deviate from the soft parent prior.  Its quantitative
and qualitative ablation is reported in
Section~\ref{sec:supp-threshold-ablation}.  SOF uses the zero-order cross-scale
transition and the fixed eight-child reference \(\gamma=1/7\).  The terminal
eight-channel latent is denormalized using training-set channel statistics and
decoded with the TRELLIS SLAT decoder.

TRELLIS-L uses the official public checkpoint: TRELLIS-L$_{10+10}$ uses 10 sparse-structure and 10 SLAT steps, TRELLIS-L$_{\mathrm{Low}}$ uses 25 of each, and TRELLIS-L$_{\mathrm{High}}$ uses 50 of each.  Unless otherwise specified,
TRELLIS-L in the appendices denotes the High configuration.

Classifier-free guidance is active at every step with the standard guidance
strength \(s=3.0\):
\begin{equation}
v_{\mathrm{cfg}}
=v_{\mathrm{null}}
+s\left(v_{\mathrm{cond}}-v_{\mathrm{null}}\right),
\qquad s=3.0.
\label{eq:supp-cfg}
\end{equation}
All reported generations use seed 42.  CSD and SOF use separate deterministic
random generators, so their assigned noise does not depend on process
scheduling.

\subsection{Toys4K Evaluation Protocol}
\label{sec:supp-evaluation}

Toys4K~\cite{stojanov2021using} is used only for testing.  All compared methods are evaluated on identical realized Toys4K subsets: 3,179 assets for all rendering metrics and the common 3,162 assets for FD\(_P\) (excluding assets where LN3Diff or OctGPT failed to generate valid geometry; on the full set, the OctGrow--TRELLIS FD\(_P\) gap is nearly unchanged).  A fixed prompt--camera manifest is reused
for all methods.  For the single-view benchmark, one of 24 stored
object-specific cameras is selected deterministically for each asset using
seed \(42\) plus the dataset index; generated and reference assets use the
same selected camera and are composited on black.

\paragraph{Image metrics.}
CLIP score~\cite{CLIP} is the mean cosine similarity between normalized
prompt and rendered-image embeddings and measures text--image semantic
alignment.  We compute Fr\'echet and kernel distances~\cite{FID,KID}
separately from Inception-v3~\cite{InceptionV3} and
DINOv2~\cite{DINOv2} features; these compare the generated and reference
rendering distributions.  KID uses subsets of size
\(\min(1000,N_{\mathrm{real}},N_{\mathrm{gen}})\).  CLIP and KID values are
multiplied by 100 in the tables.

\paragraph{Point-cloud metric.}
FD\(_P\) measures surface-geometry distribution differences using
PointNet++ features~\cite{PointNetPP}.  OctGrow and TRELLIS-L latents are
decoded with the same TRELLIS mesh decoder, while references use the
normalized ground-truth meshes.  We render depth from 150 Hammersley cameras
at \(256^2\), retain at most 512 visible points per view, and reduce the
pooled cloud to 4,000 points by farthest-point sampling with seed 0.  Each
cloud is centered and divided by its maximum point radius before extracting
the 512-dimensional feature.  FD\(_P\) is computed on the common subset for
which both generated and reference geometry decode successfully.

\subsection{Run Counts, Parameter Accounting, and Timing}
\label{sec:supp-compute}

Each trainable component is represented by one training run, and the reported
generation/evaluation is one run with seed 42.  Rank-local random streams are
used during distributed training, but they are not independent model runs and
do not imply complete determinism across every library and device.  Because only one training run is available per component, we do not report cross-run training variance.  To assess statistical reliability across evaluation assets without retraining, Table~\ref{tab:paired-ci} reports fixed-model paired bootstrap 95\% confidence intervals (\(B=1{,}000\) resamples) for OctGrow$_{\mathrm{High}}$ minus TRELLIS-L$_{\mathrm{High}}$ on the identical Toys4K evaluation subsets; only the interval for KD\(_I\) includes zero.

The CSD/SOF stack contains approximately 1.2B parameters, excluding the frozen
CLIP encoder and the shared TRELLIS SLAT decoder.  In matched memory tests, peak GPU memory is approximately 4.1\,GB for both OctGrow and TRELLIS-L after rounding; OctGrow's peak occurs at the terminal SOF stage after CSD completes.

For efficiency measurements, all methods use the same fixed manifest of 128
Toys4K prompts.  OctGrow uses the final sampling schedules specified in
Section~\ref{sec:supp-inference-settings}.  Primary timings use one NVIDIA
H200; the two-GPU OctGrow configuration assigns one H200 to each branch.  We
perform one warmup batch and synchronize the device around each timed region.
Model loading, warmup, and file I/O are excluded.  Generation latency includes
batched text encoding, CSD generation, SOF generation, and Gaussian decoding.
End-to-end latency additionally includes four \(1024^2\) RGB orbit renders per
sample.
The same seed-42 noise assignment is retained across batch sizes.  Generator
FLOPs exclude the shared SLAT decoder.

\section{Additional Qualitative Results}
\label{sec:supp-qualitative}

\subsection{Extended Text-to-3D Comparisons}

\begin{figure*}[p]
\centering
\includegraphics[width=0.98\textwidth]{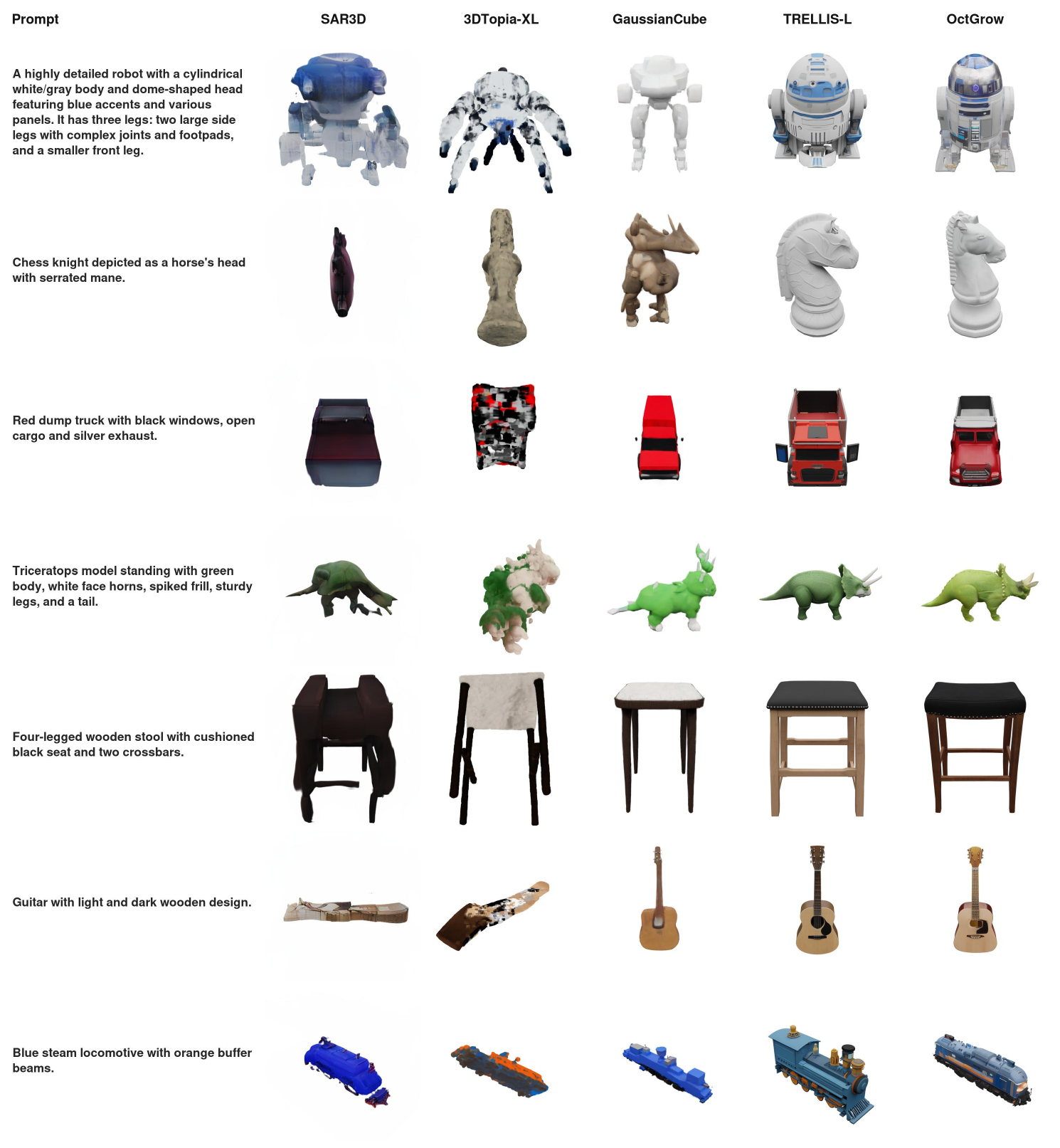}
\caption{Extended text-to-3D comparisons on seven Toys4K prompts.  Each row
uses the same text prompt, shown at left, and columns compare SAR3D,
3DTopia-XL, GaussianCube, TRELLIS-L, and OctGrow under a common visualization
layout.}
\label{fig:supp-extended-comparisons}
\end{figure*}

Figure~\ref{fig:supp-extended-comparisons} extends the comparison in Figure~\ref{fig:full-qualitative} to five methods and seven prompts spanning articulated characters,
vehicles, animals, furniture, and thin structures.  The prompts also cover a
wide range of specificity, from detailed multi-attribute descriptions of
appearance, geometry, and part configuration to short category-level phrases.
Across this range, OctGrow consistently produces plausible, high-quality 3D
assets with coherent global geometry and prompt-relevant local parts in all
shown cases.  The contrast is particularly visible in topology-sensitive
examples, where SAR3D and 3DTopia-XL often produce incomplete or severely
distorted structures and GaussianCube can simplify or alter semantic parts.
TRELLIS-L is the closest qualitative baseline; OctGrow remains comparably
coherent while providing the efficiency gains quantified in
Section~\ref{sec:supp-batch-latency}.

\subsection{Qualitative Comparison of Low and High Configurations}
\label{sec:supp-low-high}

\begin{figure*}[t]
\centering
\includegraphics[width=0.98\textwidth]{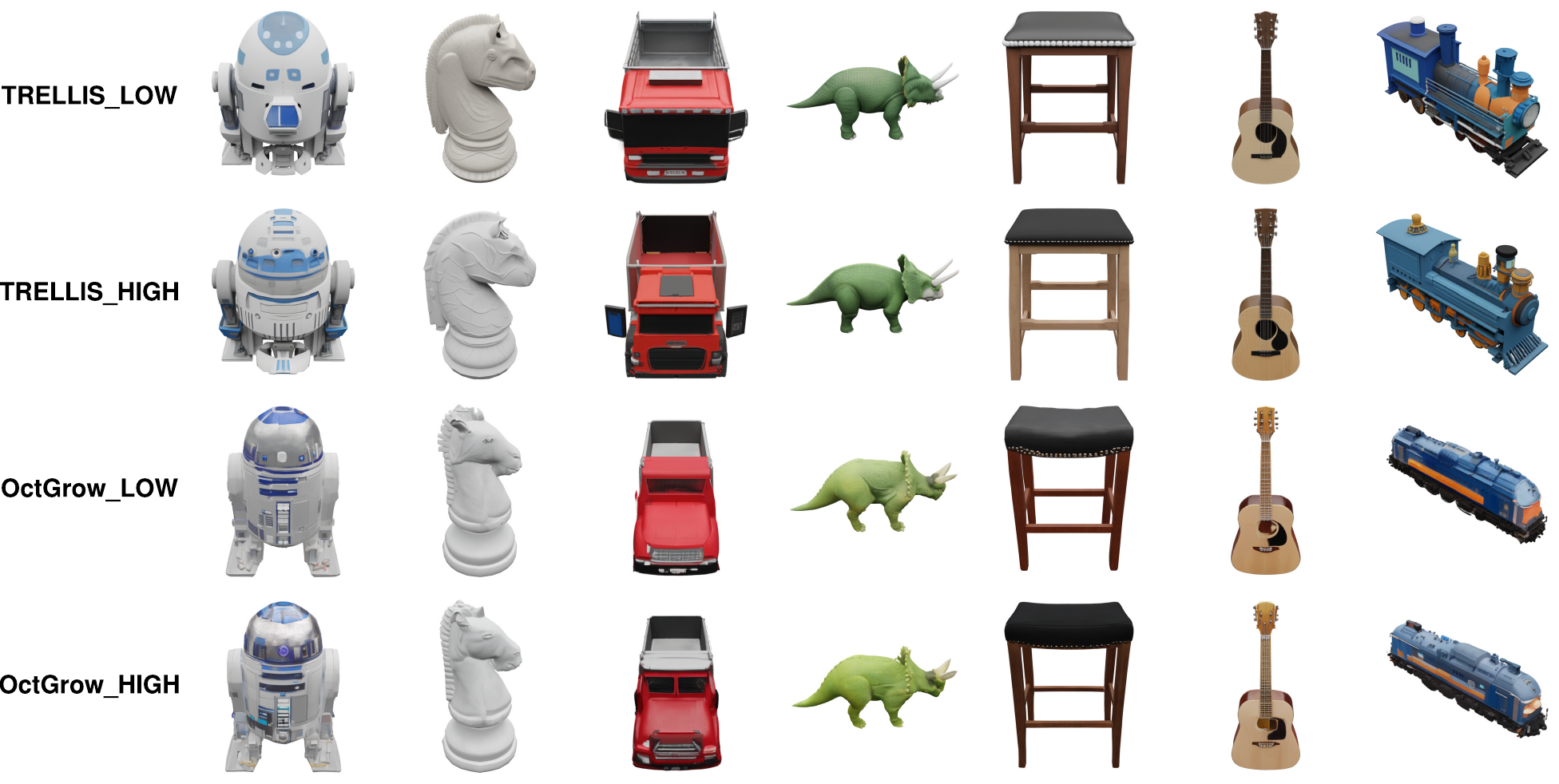}
\caption{Qualitative comparison between the Low and High configurations of
TRELLIS-L and OctGrow on seven matched prompts.  Both configurations preserve
consistent object semantics and coherent global structure, while the High
configuration produces finer materials and richer local details.  The Low
configuration provides a more aggressive efficiency--quality trade-off with
substantially lower computation and latency.}
\label{fig:supp-low-high}
\end{figure*}

Figure~\ref{fig:supp-low-high} compares the Low and High operating points of
OctGrow and TRELLIS-L on diverse object categories.  Within each method, both
configurations preserve consistent object semantics and coherent global
structure.  Increasing the sampling budget to the High configuration,
however, produces visibly finer materials, clearer local structures, and
richer surface details.  These qualitative results complement the full-set
comparison in the main paper: OctGrow$_{\mathrm{High}}$ serves as the
quality-oriented operating point, whereas OctGrow$_{\mathrm{Low}}$ retains
the overall semantic and structural quality while substantially reducing
generator computation and latency, thereby providing a more aggressive
efficiency--quality trade-off.

\section{Additional Ablations and Efficiency Analyses}
\label{sec:supp-quantitative}

\subsection{Geometry-Representation Ablation}

\begin{figure*}[t]
\centering
\includegraphics[width=0.68\textwidth]{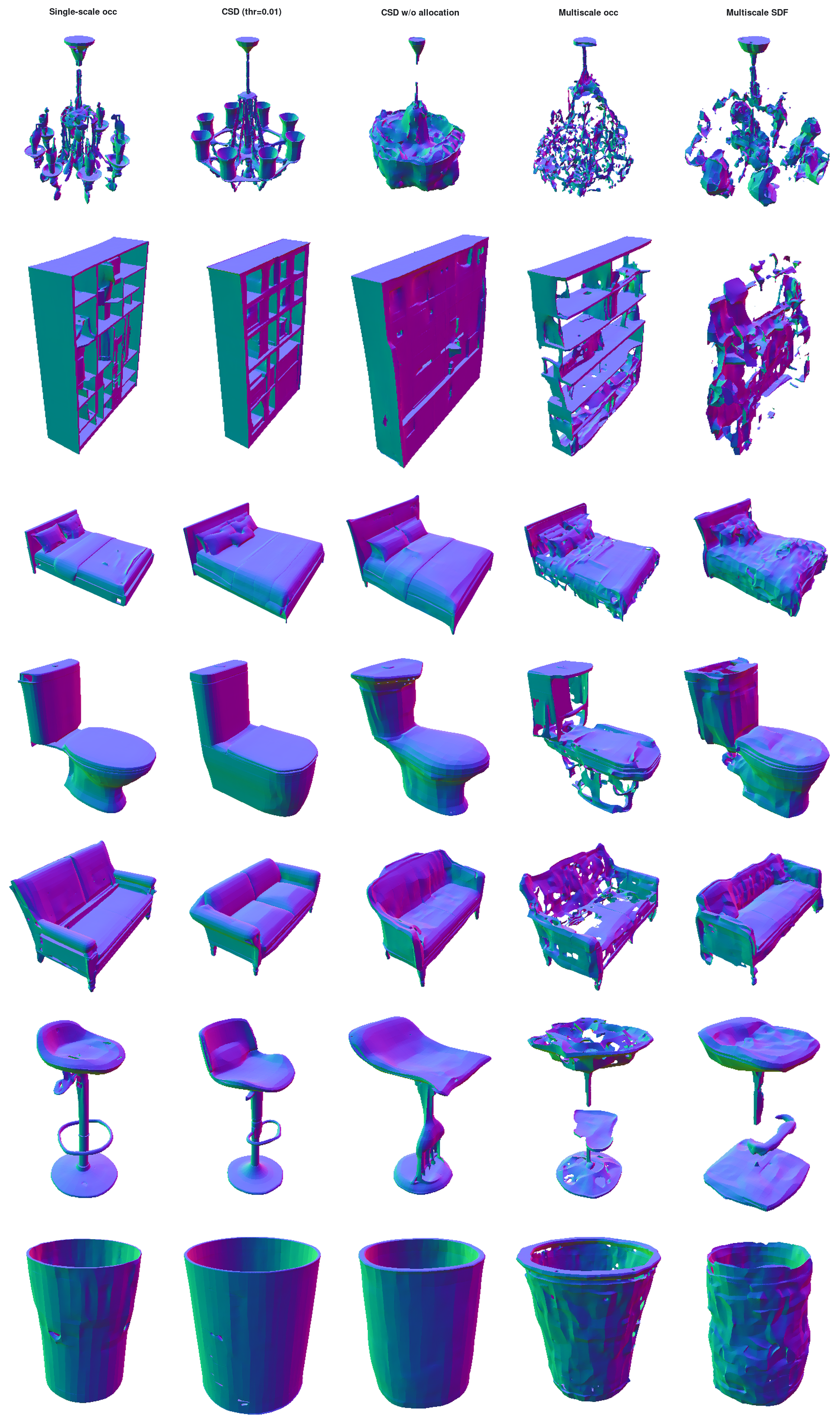}
\caption{Extended qualitative comparison of the geometry representations
evaluated in the main paper.  Columns show single-scale occupancy, CSD with
\(\tau=0.01\), CSD without allocation, multiscale occupancy, and multiscale
SDF; rows show seven matched evaluation cases.  Among the multiscale variants,
CSD consistently maintains coherent geometry.  Removing allocation causes
merged or misplaced parts, whereas multiscale occupancy and SDF exhibit
fragmentation, missing surface regions, disconnected components, and geometric
distortion.}
\label{fig:supp-geometry}
\end{figure*}

\noindent
The ablation in Table~\ref{tab:geometry-ablation} establishes CSD as the strongest
multiscale geometry representation and shows that it retains rendering quality
close to the single-scale occupancy reference.  Figure~\ref{fig:supp-geometry}
extends this comparison to seven examples spanning thin branching structures,
repeated planar layouts, smooth furniture, and compact fixtures.  Single-scale
occupancy avoids cross-scale transitions altogether, whereas CSD maintains
similarly coherent geometry while recursively constructing the computational
domain.  Thus, the degradation of the other variants is not an unavoidable
consequence of multiscale generation.

With the density target held fixed, removing the allocation prior worsens all
four reported metrics in the main paper: CSD without allocation uses the same
coarsening-consistent density targets, but a parent density constrains only the
total child density and does not specify its spatial distribution among
candidate children.  Consequently, its outputs can preserve a coarse object
extent while merging, displacing, or suppressing semantic parts, as seen in the
chandelier branches and bookshelf compartments.  Multiscale occupancy discards
scale-local density, leaving refinement underdetermined, whereas voxel-center
multiscale SDF lacks an exact child-to-parent aggregation identity for its
targets.  Repeated transitions amplify these ambiguities or inconsistencies
into fragmentation, missing surface regions, disconnected components, and
geometric distortion.  The extended comparison therefore aligns with the main
paper: among the tested multiscale representations, CSD benefits from
coarsening-consistent density targets paired with explicit parent-to-child
allocation guidance (applied as a soft prior during inference), rather than
isolating strictly enforced conservation alone.

\subsection{Density-Threshold Ablation}
\label{sec:supp-threshold-ablation}

We evaluate the positive active-domain thresholds
\(\tau\in\{0.005,0.01,0.02,0.05,0.10\}\), holding the checkpoints, conditions,
seeds, CSD schedule \([44,2,4,4]\), and SOF schedule \([15,15,10,10]\) fixed.
We additionally include \(\tau=0.00\) as the unfiltered structural limit.  The
final system uses \(\tau=0.01\).

\begin{table}[!t]
\centering
\footnotesize
\setlength{\tabcolsep}{2.5pt}
\begin{tabular}{@{}lrrrrrr@{}}
\toprule
\(\tau\)
& FD$_I$ \(\downarrow\)
& KD$_I$ \(\downarrow\)
& CLIP \(\uparrow\)
& FD$_D$ \(\downarrow\)
& KD$_D$ \(\downarrow\)
& \(N_{64}\) \(\downarrow\) \\
\midrule
0.00
& --
& --
& --
& --
& --
& 262{,}144 \\
\midrule
0.005
& 20.58
& 0.15
& 24.47
& 218.02
& 15.77
& 13{,}973.4 \\
\textbf{0.01}
& \textbf{19.66}
& \textbf{0.11}
& \textbf{24.53}
& \textbf{202.68}
& \textbf{11.95}
& 10{,}442.9 \\
0.02
& 20.23
& 0.13
& 24.44
& 214.41
& 14.07
& 10{,}020.9 \\
0.05
& 20.41
& 0.13
& 24.38
& 215.12
& 14.19
& 9{,}656.5 \\
0.10
& 20.38
& 0.12
& 24.23
& 220.42
& 14.86
& \textbf{9{,}331.3} \\
\bottomrule
\end{tabular}
\caption{Inference-threshold ablation on full Toys4K.  \(I\) and \(D\)
denote Inception-v3 and DINOv2 features.  CLIP and both KD metrics are
multiplied by 100.  \(N_{64}\) is the mean active-node count at \(64^3\)
resolution.  At \(\tau=0.00\), \(N_{64}=262{,}144\); dashes denote
unevaluated quality metrics.  Evaluated quality metrics are rounded to two
decimals.}
\label{tab:supp-threshold-ablation}
\end{table}

The CSD decoder uses a softplus-based parameterization to enforce the
non-negativity required of surface density; consequently, prediction errors
in geometrically empty cells cannot be rejected by sign and instead appear as
low-amplitude positive values after decoding.  Applying the nominal criterion
\(\rho_v>0\) would therefore activate the entire \(64^3\) candidate grid, so
\(\tau\) is introduced as a noise floor when instantiating the sparse
computational domain, removing near-zero generative residuals without
altering the continuous CSD field.

\begin{figure*}[t]
\centering
\includegraphics[width=0.82\textwidth]{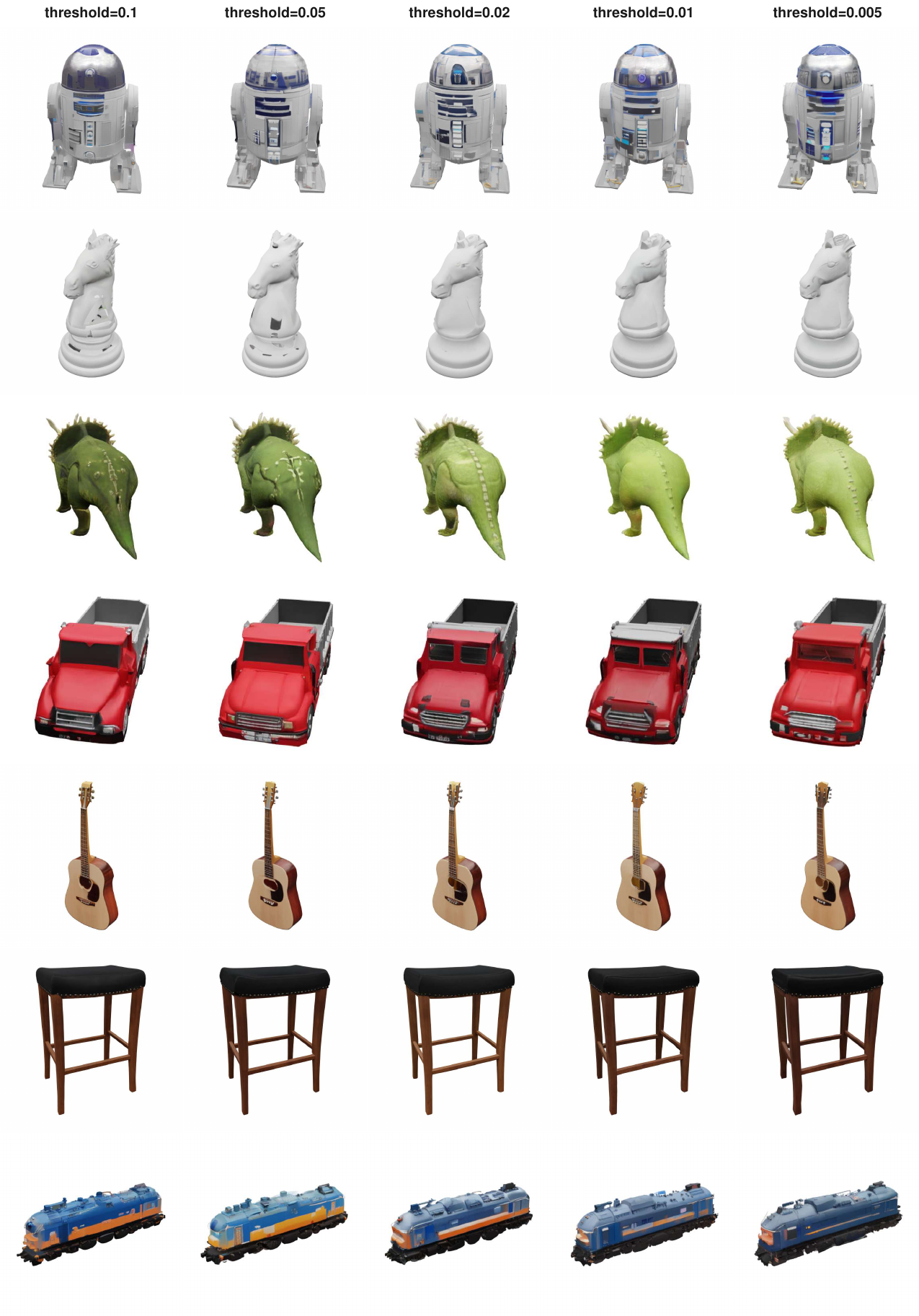}
\caption{Qualitative effect of the inference density threshold on seven
matched Toys4K cases.  Each row fixes the prompt, seed, and camera; columns
vary \(\tau\) from \(0.10\) (left) to \(0.005\) (right).  Larger thresholds retain fewer active nodes, and the matched renderings show
more visible missing surface regions and discontinuities, while reducing the
threshold below \(0.01\) yields no consistent qualitative improvement.  Aggregate
quality metrics and active-node counts are reported in
Table~\ref{tab:supp-threshold-ablation}.}
\label{fig:supp-threshold-qualitative}
\end{figure*}

Table~\ref{tab:supp-threshold-ablation} and
Figure~\ref{fig:supp-threshold-qualitative} identify two distinct failure
regimes around \(\tau=0.01\).  On the low-threshold side, reducing \(\tau\) to
\(0.005\) expands \(N_{64}\) by 33.8\%, from 10{,}442.9 to 13{,}973.4, yet
worsens every reported quality point estimate.  Correspondingly, the
\(\tau=0.005\) column in Figure~\ref{fig:supp-threshold-qualitative} shows no
systematic improvement in surface completeness or detail over \(\tau=0.01\)
across the matched examples.  The additional low-density activations therefore do not improve measured
rendering quality or visible completeness.

On the high-threshold side, increasing \(\tau\) contracts the computational
domain with fewer retained active nodes.  From \(\tau=0.01\) to \(0.10\),
\(N_{64}\) decreases by only 10.6\%, while all five quality metrics
deteriorate; CLIP and both DINOv2 distances change monotonically, and neither
Inception-based distance improves over \(0.01\).  In the matched renderings,
visible missing surface regions and discontinuities become increasingly
pronounced at larger thresholds, particularly in the chess knight and the
detailed surfaces of the robot and triceratops, whereas \(\tau=0.01\) maintains
more continuous geometry.  This post-hoc diagnostic ablation on Toys4K thus corroborates the \(\tau=0.01\)
setting pre-selected on the held-out HSSD+3D-FUTURE proxy split, achieving the
best rendering quality among the tested thresholds while showing fewer visible
surface discontinuities on the matched examples than larger thresholds.

\subsection{Sampling-Step Allocation Ablation}

The final CSD schedule is \([44,2,4,4]\), totaling 54 steps, and the final
SOF schedule is \([15,15,10,10]\), totaling 50 steps.  We compare five
allocations under fixed checkpoints, \(\tau=0.01\), conditions, and seeds.

\begin{table}[t]
\centering
\footnotesize
\setlength{\tabcolsep}{4.2pt}
\resizebox{\columnwidth}{!}{%
\begin{tabular}{@{}llrrrrrr@{}}
\toprule
CSD steps & SOF steps
& FD$_I$ \(\downarrow\)
& KD$_I$ \(\downarrow\)
& CLIP \(\uparrow\)
& FD$_D$ \(\downarrow\)
& KD$_D$ \(\downarrow\)
& FD$_P$ \(\downarrow\) \\
\midrule
\([50,50,50,50]\)
& \([50,50,50,50]\)
& 20.64 & 0.16 & 24.36 & 217.02 & 16.96 & \textbf{11.06} \\
\([10,10,15,15]\)
& \([10,10,15,15]\)
& 20.14 & 0.13 & 24.40 & 211.09 & 14.37 & 11.69 \\
\([15,15,10,10]\)
& \([15,15,10,10]\)
& 19.97 & 0.13 & 24.46 & 207.30 & 13.47 & 11.53 \\
\([44,2,4,4]\)
& \([10,10,15,15]\)
& 19.73 & 0.12 & 24.49 & 207.38 & 13.71 & 12.66 \\
\(\mathbf{[44,2,4,4]}\)
& \(\mathbf{[15,15,10,10]}\)
& \textbf{19.66} & \textbf{0.11} & \textbf{24.53}
& \textbf{202.68} & \textbf{11.95} & 12.57 \\
\bottomrule
\end{tabular}%
}
\caption{Sampling-step allocation ablation on full Toys4K.  \(I\), \(D\),
and \(P\) denote Inception-v3, DINOv2, and PointNet++ features.  CLIP and both
KD metrics are multiplied by 100.  Bold schedules identify the final
configuration; bold metric entries denote the best value in each column.
The first row uses 50 steps at every scale, totaling 400 steps across the two
branches.}
\label{tab:supp-step-allocation}
\end{table}

Table~\ref{tab:supp-step-allocation} shows that rendering quality depends more
strongly on where steps are allocated than on the raw number of solver
evaluations.  The 104-step schedule requires \(3.85\times\) fewer total steps
than using 50 steps at every scale (\(400\) steps across the two branches) and
improves all five rendering metrics over the 400-step schedule, while the
400-step schedule achieves a lower FD$_P$ (\(11.06\) vs.\ \(12.57\)).

Among schedules with comparable totals, allocating more evaluations to the
coarser stages consistently improves rendering quality.  Combining the
coarse-heavy CSD schedule \([44,2,4,4]\) with SOF \([15,15,10,10]\) gives the
best values for all five rendering metrics under the same 50-step SOF budget.
This post-hoc Toys4K ablation corroborates the CSD \([44,2,4,4]\) and SOF
\([15,15,10,10]\) schedules pre-selected on the held-out HSSD+3D-FUTURE proxy
split.

\subsection{Effect of Batch Size and Scheduling on Latency}
\label{sec:supp-batch-latency}

\begin{figure}[t]
\centering
\includegraphics[width=\columnwidth]{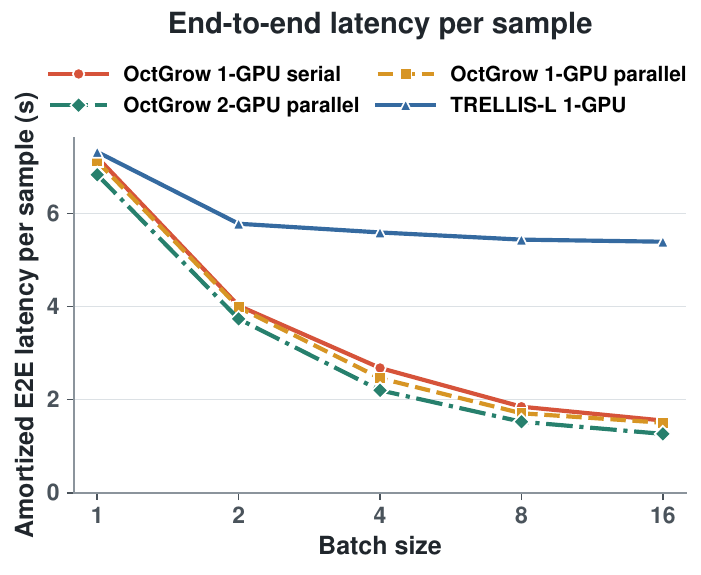}
\caption{Amortized end-to-end latency per sample as a function of
inference batch size.  All timings include completion of four \(1024^2\) RGB
orbit renders per sample.}
\label{fig:supp-batch-latency}
\end{figure}

Figure~\ref{fig:supp-batch-latency} and
Table~\ref{tab:batch-latency} show that OctGrow's advantage grows with
batch size.  At batch size \(1\), the low-resolution stages contain too few
active nodes to amortize heterogeneous-kernel dispatch, so reduced arithmetic
yields only a \(1.03\times\) speedup over TRELLIS-L.  Larger batches improve
utilization and amortize this fixed cost, raising the one-GPU pipelined speedup
to \(3.59\times\) at batch size \(16\); the two-GPU configuration reaches
\(4.28\times\).

Pipeline scheduling provides a smaller, complementary gain.
Figure~\ref{fig:supp-pipeline-schedule} explains why: the coarsest CSD stage
forms a serial prefix and the terminal SOF stage forms a serial tail, while
intermediate levels can overlap.  On one GPU, concurrent kernels also contend
for compute and memory; placing the branches on separate GPUs removes this
contention, reducing latency relative to sequential OctGrow by \(17.9\%\) at
batch size \(4\) and \(18.7\%\) at batch size \(16\).  Thus, multiscale sparse
generation supplies the primary saving, with bounded cross-branch overlap
providing an additional reduction.

\end{document}